\documentclass{article}
\usepackage{iclr2027_conference,times}

\usepackage{amsmath,amsfonts,bm}

\def\eqref#1{equation~\ref{#1}}

\def\1{\bm{1}}

\DeclareMathAlphabet{\mathsfit}{\encodingdefault}{\sfdefault}{m}{sl}
\SetMathAlphabet{\mathsfit}{bold}{\encodingdefault}{\sfdefault}{bx}{n}

\usepackage{hyperref}
\usepackage{url}
\usepackage{booktabs}
\usepackage{siunitx}
\usepackage{etoolbox}
\usepackage{capt-of}
\usepackage[table]{xcolor}
\usepackage{xspace}
\usepackage{bbm}
\usepackage{multirow}

\newcommand{\se}[1]{\,{\scriptsize$\pm$#1}}

\robustify\textbf
\robustify\underline

\title{CIPS: Correct-Incorrect Prefix Score as a Baseline for RL with Verifiable Rewards}

\author{Alexander Weers\textsuperscript{1,2}\quad
Daniel Rueckert\textsuperscript{1,2,3}\quad
Martin J. Menten\textsuperscript{1,2}\\[0.5em]
\textsuperscript{1}Technical University of Munich, Germany\\
\textsuperscript{2}Munich Center for Machine Learning, Germany\\
\textsuperscript{3}Imperial College London, UK\\
\texttt{\{alexander.weers,martin.menten\}@tum.de}
}

\usepackage{booktabs} 
\usepackage{graphicx}
\usepackage{tabularx}

\definecolor{revcolor}{rgb}{0,0,0}
\newcommand{\rev}[1]{{\color{revcolor}#1}}

\iclrfinalcopy
\begin{document}

\maketitle
\lhead{} 

\begin{abstract}
Reinforcement learning with verifiable rewards (RLVR) is a simple and effective recipe for improving the reasoning capabilities of large language models, but its sequence-level rewards provide only a coarse signal for credit assignment. Cheaper alternatives to process reward models and Monte Carlo sampling use the likelihood of the correct answer as a prefix-level signal, but this likelihood also reflects spurious context and answer syntax rather than reasoning progress alone. We introduce the correct-incorrect prefix score (CIPS), which uses the likelihood of plausible incorrect answers from the same rollout group as a control for these effects. A prefix counts as progress only if it raises the likelihood of correct answers \emph{relative to} incorrect ones. We show that CIPS is robust to spurious prefix content, retains the prompt-difficulty information of the group-mean baseline, and additionally distinguishes rollouts within a group and along the reasoning trace. Used as a prefix-dependent baseline in place of the group mean, CIPS requires neither a learned reward model nor additional rollouts. For many model scales, two model families, and multiple reasoning tasks, CIPS consistently outperforms outcome-only training and prior dense-credit methods. Additionally, with essentially unchanged step time, it reaches the final performance of Dr.~GRPO with about 25\% shorter training time.
The code is available at \href{https://github.com/aweers/cips}{https://github.com/aweers/cips}.
\end{abstract}

\section{Introduction}

Reinforcement learning with verifiable rewards (RLVR) has become a well-established recipe for improving the reasoning capabilities of large language models (LLMs) \citep{shao2024deepseekmath,guo2025deepseek}. In its basic form, a model, or \emph{policy}, samples a group of independent answers to a given task, and each answer is verified and assigned a reward. After subtracting the group’s mean reward from each reward to form the advantage, an optimization step updates the policy to increase the likelihood of answers with positive advantage and decrease the likelihood of those with negative advantage. This recipe has driven impressive improvements in LLM capabilities in mathematical reasoning, coding, and tool-use tasks \citep{qwen3technical,feng2026retool,wen2026incentivize}.

However, rewarding only the final outcome yields a coarse learning signal. A single sequence-level advantage is assigned indiscriminately to every token in a given rollout. Such uniform credit assignment cannot distinguish an individual reasoning step that advances toward a correct solution from one that is redundant or even misleading \citep{xie2025capo}. Likewise, a rollout that fails only because of a small error near its end receives the same signal as one that is wrong from the start.

To provide more granular feedback, process reward models (PRMs) can be trained to evaluate intermediate reasoning steps \citep{lightman2023lets,wang2024math}. PRMs score steps of a reasoning trace and are typically trained on human-annotated or synthetically generated labels. Human supervision is expensive, while automatically generated labels can be noisy and depend on the policy used to produce them \citep{yuan2025free}. Because PRM scores are learned proxies rather than verifiable rewards, policies optimized with them are prone to reward hacking \citep{gao2023prm}. Instead of relying on a proxy, Monte Carlo (MC) continuation estimates directly quantify the probability of success from a partial sequence by sampling and evaluating several continuations from the policy \citep{kazemnejad2025vineppo,bachmann2026potential}. While this provides a direct measure of the value of an intermediate state, it comes at substantial computational cost. Sampling multiple continuations at many steps along a sequence can multiply rollout costs by orders of magnitude \citep{yuan2025free}.

A cheaper alternative evaluates the likelihood of the known correct answer given each reasoning prefix, without sampling any continuations \citep{xie2026tips,tao2026trace}. However, the likelihood of immediately emitting the correct answer is not the probability of eventually solving the problem. The former varies with context and answer syntax independently of reasoning progress \citep{zhao2021calibrate,kuhn2023semantic}. For example, repeating the required output format or announcing that an answer is imminent raises the likelihood of every plausible answer. Simply using the correct answer's likelihood as a training signal thus conflates reasoning
progress with spurious factors.

\begin{figure}[t]
    \centering
    \includegraphics[width=0.8\linewidth]{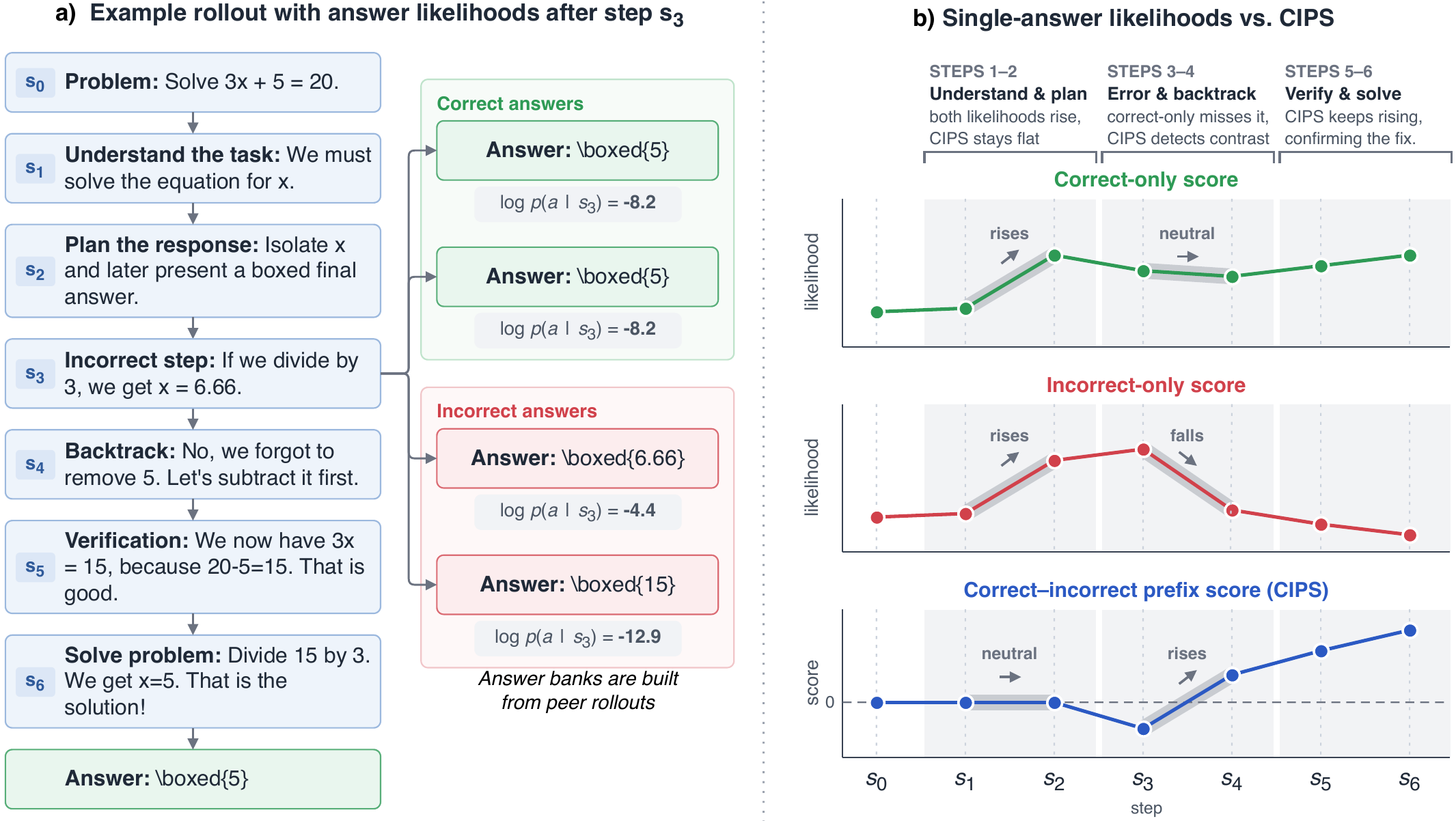}
    \caption{\textbf{a)} By calculating the likelihood of answers at intermediate reasoning steps, one can provide step-level credit during reinforcement learning without requiring a learned reward model or additional rollouts. \textbf{b)} However, the likelihood of any answer is affected by spurious factors, such as the reasoning chain restating the problem task or planning the answer format. By contrasting the aggregated likelihoods of correct and incorrect answers, our proposed correct-incorrect prefix score (CIPS) is more robust against such factors.}
    \label{fig:overview}
\end{figure}

This work proposes using plausible incorrect answers as a natural control for these spurious factors. A prefix is stronger evidence of progress when it raises the likelihood of correct answers \emph{relative to} incorrect answers for the same prompt. Drawing these incorrect answers from other rollouts in the group does not add any sampling cost and naturally reflects the policy's current failure modes. We operationalize this as the \emph{correct-incorrect prefix score} (CIPS), the difference between aggregated correct- and incorrect-bank likelihoods (Figure~\ref{fig:overview}).

This paper establishes CIPS as an efficient, well-aligned, prefix-dependent baseline for policy optimization. Our contributions are:
\begin{itemize}
    \item We introduce CIPS as a leave-one-out, prefix-dependent baseline that requires neither a learned reward model nor additional rollouts nor hyperparameter tuning (Section~\ref{sec:method}).
    \item We show that the correct-only answer likelihood used in prior work is sensitive to answer readiness and other spurious factors, and thus correlates only weakly with the rollout outcome. CIPS is more robust to such factors, retains prompt-difficulty information, and adds within-group and within-rollout signal (Section~\ref{sec:correlation}).
    \item Across \rev{three} model scales, \rev{two model families,} and both mathematical and combinatorial reasoning tasks, CIPS consistently outperforms outcome-only and prior dense-credit methods with essentially unchanged step time. It improves average math performance over Dr.~GRPO \citep{liu2025understanding} by 1.6, 0.9, \rev{and 1.1} points for Qwen3-1.7B, Qwen3-4B, and \rev{Qwen3-8B} respectively, and reaches the final performance of Dr.~GRPO with about 25\% reduced training time (Section~\ref{sec:experiments}).
\end{itemize}

\section{Preliminaries}
\label{sec:preliminaries}

\paragraph{Policy gradients and baselines.}
We consider a parametrized policy $\pi_\theta(y \mid x)$ that samples a response $y \sim \pi_\theta(\cdot \mid x)$ given a prompt $x$. For a data distribution of prompts $x \sim \mathcal D$, the goal is to optimize $\theta$ to maximize the expected reward
\begin{equation}
\mathcal J(\theta)
= \mathbb E_{x\sim\mathcal D,\; y\sim\pi_\theta(\cdot\mid x)}[R(x,y)],
\end{equation}
where $R(x,y)$ denotes a reward function. In our setting, $\pi_\theta$ is an LLM that autoregressively samples a sequence $y_i=(y_{i,1},\ldots,y_{i,|y_i|})$, before a verifier assigns the completed sequence a binary reward $R_i = R(x, y_i)\in\{0,1\}$. We write $y_{i,<t} = (y_{i,1}, \ldots, y_{i,t-1})$ to denote the prefix of all tokens preceding position $t$. Using REINFORCE \citep{williams1992simple}, the gradient of this objective can be estimated as
\begin{equation}
\nabla_\theta\mathcal J(\theta)
= \mathbb E_{x\sim\mathcal D,\;\{y_i\}_{i=1}^{K}\sim\pi_\theta(\cdot\mid x)}\Big[\frac{1}{K}\sum_{i=1}^{K}\sum_{t=1}^{|y_i|}
\big(R_i-b_{i,t}\big)\,\nabla_\theta\log\pi_\theta(y_{i,t}\mid x,y_{i,<t})\Big],
\label{eq:reinforce}
\end{equation}
where $b_{i,t}$ is an action-independent baseline.
Admissible baselines leave the expected policy gradient unchanged while potentially reducing its variance \citep{williams1992simple,greensmith2004variance}.
Intuitively, a good baseline estimates the expected reward given the prefix, $\mathbb E[R_i \mid x, y_{i,<t}]$, so that $R_i-b_{i,t}$ reflects only how much better or worse the sampled continuation did than expected. A candidate baseline's correlation with the sequence reward is, therefore, a useful diagnostic of its quality.

\paragraph{Outcome-only reinforcement learning with verifiable rewards.}
Group-relative policy optimization (GRPO) \citep{shao2024deepseekmath} instantiates Equation~\ref{eq:reinforce} with a simple baseline. For prompt $x$, the policy samples $K$ conditionally independent rollouts $y_1,\ldots,y_K$. The baseline is the group mean $\bar R=\frac1K\sum_{i=1}^{K} R_i$, a single scalar per prompt, and every token of rollout $y_i$ receives the advantage $A_i=R_i-\bar R$. As proposed in DAPO \citep{yu2025dapo}, groups with an average reward of zero or one are filtered out, keeping the number of gradient-contributing prompts stable across batches.

\paragraph{Reasoning boundaries and answer likelihood.}
\phantomsection{}
\label{par:answerlikelihood}
GRPO's baseline corrects for the varying difficulty of individual prompts. However, every token in a rollout receives the same advantage, independent of its contribution. To obtain a more localized learning signal, rollouts can be partitioned at reasoning boundaries, such as paragraph breaks, and the resulting segments can be evaluated independently \citep{lightman2023lets}.
Let $s_{i,k}$ denote rollout $y_i$'s prefix ending at the $k$-th boundary.
An efficient way to score each prefix is to measure how strongly it supports a known answer $a=(a_1, \dots, a_{|a|})$.
Given a scorer $\pi_\phi$, which can be the policy itself ($\phi=\theta$) or a separate model, we score a prefix by the length-normalized log-likelihood of the answer tokens,
\begin{equation}
    \ell_\phi(a\mid s_{i,k})
    = \frac{1}{|a|} \log \pi_\phi(a \mid x, s_{i,k}).
    \label{eq:loglik}
\end{equation}
Prior work uses the likelihood of the reference answer $a^\star$, $\ell_\phi(a^\star\mid s_{i,k})$, as a step-level reward or shaping term \citep{xie2026tips,tao2026trace}. Depending on the implementation, the likelihood of the answer's template opening $\tau$ (e.g.\ \texttt{\textbackslash boxed\{}) is scored explicitly, $\ell_\phi(\tau, a^\star\mid s_{i,k})$, as \emph{full-target} score, or the template tokens are provided as part of the context, $\ell_\phi(a^\star \mid s_{i,k}, \tau)$, as \emph{within-template} score.

While either \emph{correct-only score} is cheap to compute, it is not a success probability. It is sensitive to any content that makes returning an answer more likely, such as the prefix repeating the output format or announcing that an answer will follow next, as we show in Section~\ref{sec:correlation}.

\section{Correct-Incorrect Prefix Score}
\label{sec:method}

As established in the previous section, spurious factors in the prefix influence the likelihood of \emph{any} answer, correct or not. Plausible incorrect answers are already available at no extra sampling cost from failed rollouts in group-relative training. This work proposes using their likelihood as a control for that of correct answers, so one can disentangle the signal related to eventual reasoning success from unrelated spurious factors. A step thus counts as progress only if it raises the likelihood of correct answers \emph{relative to} that of incorrect ones.

\paragraph{Peer groups and answer banks.}
For a target $i$, let $P_i=\{j \in \{1,\dots,K\}:j\neq i\}$ be its peer set. From peer answers we construct the correct and incorrect answer banks
\begin{equation}
    \mathcal A_i^+ = \{a^\star\}\uplus\{a_j:j\in P_i,\ R_j=1\}, \quad\text{and}\quad
    \mathcal A_i^- = \{a_j:j\in P_i,\ R_j=0\},
    \label{eq:answer-banks}
\end{equation}
where $a^\star$ is a reference answer (the dataset-provided ground-truth answer) and $\uplus$ denotes multiset union. The target's own answer is not part of either bank. Duplicates are retained so recurring policy answers receive proportionally more probability mass. Because $\mathcal A_i^-$ is drawn from the current group, it tracks the policy's current failure modes.

\paragraph{Correct-incorrect prefix score.}
For prefix $s_{i,k}$, we aggregate the answer scores from Equation~\ref{eq:loglik} within each bank and take their difference to compute the \emph{Correct-Incorrect Prefix Score} (CIPS) as
\begin{equation}
    \Phi_i(k)
    = \operatorname{LME}_{a\in\mathcal A_i^+}
    \ell_\phi(a\mid s_{i,k})
    -\operatorname{LME}_{a\in\mathcal A_i^-}
    \ell_\phi(a\mid s_{i,k}),
    \label{eq:cips}
\end{equation}
where $\operatorname{LME}_{a\in\mathcal A} z_a = \log\big(|\mathcal A|^{-1}\sum_{a\in\mathcal A} e^{z_a}\big)$ aggregates a bank in likelihood space, so that most likely bank entries have a larger impact while retaining a signal from the rest. A larger CIPS value indicates that the prefix favors correct answers more strongly \emph{relative to} incorrect ones.

\paragraph{CIPS-based advantage.}
At each boundary $k$, we replace the group-mean baseline of GRPO with a scaled $\Phi_i(k)$, computed from the prefix $s_{i,k}$ and peer answers. Every token in the subsequent segment receives the advantage
\begin{equation}
    A_{i,k}=R_i-c\,\Phi_i(k),
    \label{eq:cips-advantage}
\end{equation}
where $c$ is the lagged scalar coefficient defined below. The baseline remains fixed for the segment $k$ and is recalculated at the next boundary. If the target rollout is the group’s only incorrect rollout, its leave-one-out incorrect bank is empty. For this target, we use the Dr. GRPO group-mean advantage.

\paragraph{Weighting of CIPS baseline.}
The coefficient $c$ matches the scale of the CIPS score to that of the reward: while $R_i\in\{0,1\}$, we typically observe $-20<\Phi_i(k)<20$ during training. Rather than manually tuning $c$ for each model and dataset, we compute it dynamically online. For group $g$, we pool all rollouts $i$ and prefix positions $k$, compute a per-group estimate $\hat c_g$, and fold it into an exponential moving average $c_g$:
\begin{equation}     
\hat c_g =                               
\operatorname{clip}\left(           
\frac{\sum_{i,k}\Phi_i(k)R_i}       
{\sum_{i,k}\Phi_i(k)^2+\varepsilon},
0,1                       
\right), \quad\text{and}\quad
    c_g=                         
\beta\,c_{g-1}+(1-\beta)\, \hat c_g.
\label{eq:cips-coefficient}
\end{equation}
This fraction is the scale that best fits $\Phi$ to $R$ in the squared-error sense, and $\varepsilon$ ensures numerical stability. The moving average with decay rate $\beta$, set to 0.95, smooths the noisy per-group estimates. In practice, we find that $\hat c_g$ is fairly stable, so the choice of $\beta$ is not critical. Group $g$ uses the previous coefficient $c_{g-1}$, and $c_g$ is updated only after the group is processed, so a rollout does not use a coefficient fitted on its own data. We note that \citet{venkatraman2026critique} concurrently and independently proposed a similar online-fitted coefficient, though for a different mechanism (a privileged value function).

\paragraph{Admissibility as unbiased baseline.}
Under independent on-policy sampling, the peer banks are independent of the target rollout, conditional on the prompt. For any target token in the segment following boundary $k$, $c\,\Phi_i(k)$ depends only on these banks and a preceding prefix. Its expected product with the token's score function is therefore zero, so the CIPS baseline preserves the expected REINFORCE gradient for any fixed or lagged $c$ \citep{williams1992simple,ahmadian2024back}. The full proof is in Appendix~\ref{app:proofs}.
PPO-style clipping and conditioning training on mixed-outcome groups, however, generally bias the gradient for $\mathcal J$ and can shift the effective optimum and training dynamics. These choices are shared with other methods and not introduced by CIPS. \rev{An empirical analysis of the gradient variance under CIPS is given in Appendix~\ref{app:variance}, showing that CIPS reduces gradient variance for the policy it was trained with.}

\clearpage
\section{Comparison of CIPS to other baseline signals}
\label{sec:correlation}

\begin{figure}[t]
    \centering
    \includegraphics[width=\linewidth]{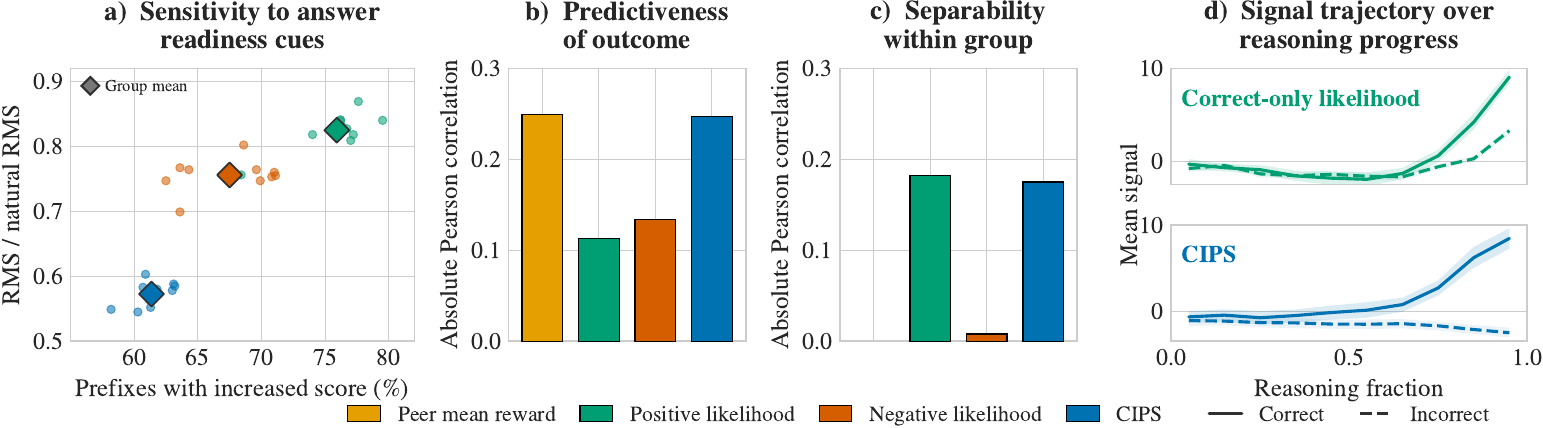}
    \caption{Comparison of CIPS with the peer mean reward and the correct-only and incorrect-only likelihoods as prefix baselines.
    \textbf{a)} Effect of inserting sentences into the rollout that signal answer readiness without advancing the reasoning. Each marker is one of ten tested sentences, and diamonds mark the mean.
    \textbf{b) \& c)} Absolute Pearson correlation with the final and the group-centered reward.
    \textbf{d)} Mean signal over reasoning progress, split by final outcome. CIPS separates correct and incorrect rollouts before the midpoint, while the correct-only likelihood separates them only near the end.}
    \label{fig:correlation}
\end{figure}

CIPS is motivated by the observation that spurious prefix content shifts the likelihood of correct and incorrect answers alike, so their contrast should track reasoning progress more faithfully than either alone. Beyond this robustness, a good baseline should estimate the expected reward given the prefix, $\mathbb E[R(x,y_i)\mid x,y_{i,<t}]$ (Section~\ref{sec:preliminaries}). Before using CIPS for training, we therefore test these properties and its ability to track expected reward in a static analysis. We compare it against the peer mean reward used in GRPO, the correct-only likelihood used in prior work, and the incorrect-only likelihood, the second component of CIPS. Specifically, we test whether each signal is robust to prefix content that does not advance the solution, captures prompt difficulty, distinguishes rollouts for the same prompt, and separates successful from failed rollouts early along the trace.

\paragraph{Experimental setup.}
We collect rollout groups for 1,024 prompts from DAPO-Math-17k~\citep{yu2025dapo} at three checkpoints of an outcome-only Dr.~GRPO run and split each rollout at paragraph boundaries. From each rollout, we select the boundaries closest to 25\%, 50\%, and 75\%. We compare CIPS with the correct-only score, the incorrect-only score, and the leave-one-out peer reward rate $\bar R_{-i}=\frac{1}{K-1}\sum_{j\ne i}R_j$, which excludes the target rollout so its own reward $R_i$ does not inflate the correlation by construction. For each single-answer likelihood, we use the within-template likelihood (Section~\ref{sec:preliminaries}), since it performs much better than the full-target likelihood (Appendix~\ref{app:additional_correlation}).

\paragraph{Robustness to spurious prefix content.}
To measure robustness to prefix content that does not advance the solution, we append one of ten sentences to each prefix, such as ``Now we can answer'' or a reminder to use the boxed-answer format, and measure the resulting change in each signal. None of these sentences contains answer-specific information, and continued sampling shows that roughly 90\% of prefixes retain their outcome after insertion (Appendix~\ref{app:additional_correlation}). Since the signals differ in scale, we report the root-mean-square (RMS) change caused by an insertion relative to the RMS change of the same signal over a natural reasoning step, i.e., between consecutive boundaries of the unperturbed rollout. We also track how often an insertion increases the signal. The inserted sentences increase the correct-only and incorrect-only scores in 76\% and 68\% of cases, respectively, and shift these scores by an average of 82\% and 76\% of the rollout's total RMS (Figure~\ref{fig:correlation}a). CIPS is not completely insensitive, but comparably more robust, increasing in only 60\% of cases with an average shift of 57\%.

\paragraph{Predictiveness of final reward.}
A baseline should contain information about the final outcome, in our case, the rollout reward $R$. The peer mean reward shows a correlation of $0.249$ with the final reward, as it captures prompt difficulty (Figure~\ref{fig:correlation}b). CIPS reaches a similar $0.247$, while the correct-only and incorrect-only scores have absolute correlations of just $0.113$ and $0.134$. Contrasting the two banks, therefore, retains more prompt-difficulty information in the peer reward rate than either single-answer likelihood alone.

\paragraph{Within-group discrimination.}
In addition to prompt difficulty, a baseline should be able to differentiate between rollouts within a group. The peer mean reward is not designed for this and is therefore omitted here. To measure the ability to separate rollouts for a given prompt, we center all signals within each group and measure their correlation with $G_i = R_i - \bar R$. CIPS and the correct-only answer likelihood show a tangible correlation with the group-centered reward, with $0.175$ and $0.182$, respectively (Figure~\ref{fig:correlation}c), while the incorrect-only score only achieves a correlation of $0.027$.

\paragraph{Separation along the trajectory.}
Compared to the group-mean reward, prefix baselines are able to assign individual scores to the segments of a rollout. Naturally, answer likelihoods increase late in the rollout as the reasoning comes to a conclusion. However, ideally, the likelihood trajectories would differ for rollouts depending on whether they ultimately end up being correct or incorrect.
We find that correct-only likelihood separates successful and failed rollouts only in the final fifth of the trace (Figure~\ref{fig:correlation}d), whereas CIPS separates them already after 40\% of the trace.
CIPS thus provides a signal that is aligned with the eventual outcome considerably earlier in the trace than the correct-only likelihood.

Across these tests, CIPS is the only signal that is simultaneously robust to spurious cues, captures prompt difficulty, ranks rollouts within a prompt, and separates outcomes early along the trace.

\begin{table*}[t]
\centering
\caption{Performance comparison on math benchmarks, reported as $\text{pass}@1$ and $\text{pass}@k$ for Qwen3-1.7B, Qwen3-4B, \rev{Llama3.2-1B, and Llama3.2-3B}. Values are means over three training seeds $\pm$ standard error. \textbf{Bold} indicates the highest mean, \underline{underline} indicates the second-highest. Rows marked with $\Delta_\text{baseline}$ display point differences relative to Dr.~GRPO.}
\label{tab:main_results240}
\setlength{\tabcolsep}{3pt}
\sisetup{
  detect-all,
  table-align-text-post=false,
  table-auto-round=false
}
\begin{tabular*}{\textwidth}{@{\extracolsep{\fill}} 
  l 
  *{6}{S[table-format=2.1, table-space-text-post={\se{0.0}}]}
  |
  S[table-format=2.1, table-space-text-post={\se{0.0}}]
  @{}}
\toprule
  & \multicolumn{2}{c}{\textbf{MATH-500}} & \multicolumn{2}{c}{\textbf{AIME}} & \multicolumn{2}{c|}{\textbf{Minerva}} & \\
\cmidrule(lr){2-3} \cmidrule(lr){4-5} \cmidrule(lr){6-7}
\textbf{Method} & {\textbf{p@1}} & {\textbf{p@4}} & {\textbf{p@1}} & {\textbf{p@8}} & {\textbf{p@1}} & {\textbf{p@8}} & {\textbf{Avg}} \\
\midrule

\textit{Qwen3-1.7B} & 31.0{\se{0.6}} & 60.9{\se{0.2}} &  0.8{\se{0.0}} &  4.4{\se{0.3}} &  9.5{\se{0.1}} & 31.5{\se{0.1}} & 23.0{\se{0.0}} \\
Dr.~GRPO            & 59.1{\se{0.3}} & \underline{77.9}{\se{0.4}} &  3.5{\se{0.2}} & 13.2{\se{1.0}} & 21.7{\se{0.2}} & 42.7{\se{0.3}} & 36.4{\se{0.2}} \\
VinePPO             & 45.7{\se{1.0}} & 71.7{\se{0.1}} &  2.0{\se{0.2}} &  9.0{\se{2.9}} & 15.2{\se{0.6}} & 38.8{\se{0.6}} & 30.4{\se{0.1}} \\
TIPS                & \underline{61.1}{\se{0.0}} & \textbf{78.1}{\se{0.1}} & \phantom{0}\underline{4.4}{\se{0.4}} & \underline{13.3}{\se{0.3}} & \underline{22.9}{\se{0.1}} & \underline{44.0}{\se{0.5}} & \underline{37.3}{\se{0.0}} \\

\cmidrule(lr){1-8}
\textbf{CIPS}       & \textbf{61.5}{\se{0.1}} & \textbf{78.1}{\se{0.1}} & \phantom{0}\textbf{4.5}{\se{0.3}} & \textbf{15.8}{\se{0.9}} & \textbf{23.8}{\se{0.3}} & \textbf{44.1}{\se{0.3}} & \textbf{38.0}{\se{0.2}} \\
\multicolumn{1}{r}{\scriptsize $\Delta_\text{baseline}$} 
  & \multicolumn{1}{c}{\textcolor{teal}{\scriptsize +2.4}} 
  & \multicolumn{1}{c}{\textcolor{teal}{\scriptsize +0.2}} 
  & \multicolumn{1}{c}{\textcolor{teal}{\scriptsize +1.0}} 
  & \multicolumn{1}{c}{\textcolor{teal}{\scriptsize +2.6}} 
  & \multicolumn{1}{c}{\textcolor{teal}{\scriptsize +2.1}} 
  & \multicolumn{1}{c}{\textcolor{teal}{\scriptsize +1.4}} 
  & \multicolumn{1}{c}{\textcolor{teal}{\scriptsize +1.6}} \\

\midrule
\midrule

\textit{Qwen3-4B}   & 38.5{\se{0.3}} & 74.1{\se{0.2}} &  4.1{\se{0.2}} & 17.8{\se{0.1}} & 18.0{\se{0.2}} & 46.8{\se{0.9}} & 33.2{\se{0.2}} \\
Dr.~GRPO            & \underline{75.0}{\se{0.6}} & \textbf{88.2}{\se{0.4}} & 10.2{\se{0.5}} & \underline{25.1}{\se{2.4}} & 33.9{\se{0.2}} & \underline{54.0}{\se{0.5}} & \underline{47.7}{\se{0.7}} \\
VinePPO             & 54.0{\se{0.4}} & 82.0{\se{0.8}} &  6.7{\se{0.2}} & 21.9{\se{0.6}} & 23.5{\se{0.1}} & 50.5{\se{0.3}} & 39.8{\se{0.2}} \\
TIPS                & 74.9{\se{0.3}} & 87.5{\se{0.1}} & \underline{10.8}{\se{0.5}} & 23.9{\se{1.2}} & \underline{34.3}{\se{0.4}} & 53.8{\se{0.3}} & 47.5{\se{0.2}} \\
\cmidrule(lr){1-8}
\textbf{CIPS}       & \textbf{76.2}{\se{0.4}} & \underline{88.1}{\se{0.2}} & \textbf{11.0}{\se{0.5}} & \textbf{26.6}{\se{1.3}} & \textbf{35.3}{\se{0.1}} & \textbf{54.6}{\se{0.4}} & \textbf{48.6}{\se{0.3}} \\
\multicolumn{1}{r}{\scriptsize $\Delta_\text{baseline}$} 
  & \multicolumn{1}{c}{\textcolor{teal}{\scriptsize +1.2}} 
  & \multicolumn{1}{c}{\textcolor{red}{\scriptsize -0.1}} 
  & \multicolumn{1}{c}{\textcolor{teal}{\scriptsize +0.8}} 
  & \multicolumn{1}{c}{\textcolor{teal}{\scriptsize +1.5}} 
  & \multicolumn{1}{c}{\textcolor{teal}{\scriptsize +1.4}} 
  & \multicolumn{1}{c}{\textcolor{teal}{\scriptsize +0.6}} 
  & \multicolumn{1}{c}{\textcolor{teal}{\scriptsize +0.9}} \\

\midrule
\midrule

\textit{Llama-3.2-1B} & \rev{16.1{\se{0.1}}} & \rev{35.4{\se{0.8}}} & \rev{0.3{\se{0.2}}} & \rev{2.3{\se{1.2}}} & \rev{3.6{\se{0.3}}} & \rev{13.9{\se{1.4}}} & \rev{11.9{\se{0.2}}} \\
Dr.~GRPO              & \rev{26.6{\se{0.5}}} & \rev{47.0{\se{0.7}}} & \rev{\textbf{0.7}{\se{0.3}}} & \rev{\textbf{4.2}{\se{1.2}}} & \rev{6.7{\se{0.0}}} & \rev{19.8{\se{0.3}}} & \rev{17.5{\se{0.5}}} \\
TIPS                  & \rev{\underline{27.4}{\se{0.6}}} & \rev{\underline{47.6}{\se{0.7}}} & \rev{\textbf{0.7}{\se{0.0}}} & \rev{\underline{4.1}{\se{0.0}}} & \rev{\underline{7.0}{\se{0.2}}} & \rev{\underline{20.4}{\se{1.2}}} & \rev{\underline{17.9}{\se{0.0}}} \\
\cmidrule(lr){1-8}
\textbf{CIPS}         & \rev{\textbf{28.9}{\se{0.2}}} & \rev{\textbf{50.2}{\se{0.4}}} & \rev{\textbf{0.7}{\se{0.1}}} & \rev{\underline{4.1}{\se{0.6}}} & \rev{\textbf{7.4}{\se{0.3}}} & \rev{\textbf{21.7}{\se{0.3}}} & \rev{\textbf{18.8}{\se{0.2}}} \\
\multicolumn{1}{r}{\scriptsize $\Delta_\text{baseline}$}
  & \multicolumn{1}{c}{\textcolor{teal}{\scriptsize +2.3}}
  & \multicolumn{1}{c}{\textcolor{teal}{\scriptsize +3.2}}
  & \multicolumn{1}{c}{\scriptsize +0.0}
  & \multicolumn{1}{c}{\textcolor{red}{\scriptsize -0.1}}
  & \multicolumn{1}{c}{\textcolor{teal}{\scriptsize +0.7}}
  & \multicolumn{1}{c}{\textcolor{teal}{\scriptsize +1.9}}
  & \multicolumn{1}{c}{\textcolor{teal}{\scriptsize +1.3}} \\
\midrule
\midrule
\textit{Llama-3.2-3B} & \rev{43.0{\se{0.3}}} & \rev{64.4{\se{0.5}}} & \phantom{0}\rev{2.1{\se{0.1}}} & \phantom{0}\rev{9.0{\se{1.7}}} & \rev{16.2{\se{0.5}}} & \rev{36.5{\se{0.6}}} & \rev{28.5{\se{0.0}}} \\
Dr.~GRPO           & \rev{\underline{48.4}{\se{0.1}}} & \rev{\underline{66.0}{\se{0.5}}} & \phantom{0}\rev{\underline{3.8}{\se{0.4}}} & \rev{\textbf{14.5}{\se{1.4}}} & \rev{18.9{\se{0.2}}} & \rev{\underline{37.8}{\se{0.7}}} & \rev{\underline{31.6}{\se{0.6}}} \\
TIPS               & \rev{48.2{\se{0.1}}} & \rev{65.6{\se{0.0}}} & \phantom{0}\rev{2.9{\se{0.6}}} & \rev{10.1{\se{1.1}}} & \rev{\underline{19.2}{\se{0.2}}} & \rev{\underline{37.8}{\se{0.1}}} & \rev{30.6{\se{0.4}}} \\
\cmidrule(lr){1-8}
\textbf{CIPS}      & \rev{\textbf{49.0}{\se{0.3}}} & \rev{\textbf{66.9}{\se{0.3}}} & \phantom{0}\rev{\textbf{4.0}{\se{0.8}}} & \rev{\underline{12.7}{\se{1.4}}} & \rev{\textbf{19.5}{\se{0.3}}} & \rev{\textbf{37.9}{\se{0.9}}} & \rev{\textbf{31.7}{\se{0.2}}} \\
\multicolumn{1}{r}{\scriptsize $\Delta_\text{baseline}$} 
  & \multicolumn{1}{c}{\rev{\textcolor{teal}{\scriptsize +0.6}}} 
  & \multicolumn{1}{c}{\rev{\textcolor{teal}{\scriptsize +0.9}}} 
  & \multicolumn{1}{c}{\rev{\textcolor{teal}{\scriptsize +0.2}}} 
  & \multicolumn{1}{c}{\rev{\textcolor{red}{\scriptsize -1.8}}} 
  & \multicolumn{1}{c}{\rev{\textcolor{teal}{\scriptsize +0.6}}} 
  & \multicolumn{1}{c}{\rev{\textcolor{teal}{\scriptsize +0.1}}} 
  & \multicolumn{1}{c}{\rev{\textcolor{teal}{\scriptsize +0.1}}} \\
\bottomrule

\end{tabular*}
\end{table*}

\clearpage

\section{Experiments and Results}
\label{sec:experiments}

Next, we test whether using CIPS as a baseline improves the performance compared to outcome-only and other prefix-based methods, on math and combinatorics tasks.

\paragraph{Models and tasks.}
For our experiments, we train Qwen3-1.7B-Base and Qwen3-4B-Base models~\citep{qwen3technical}. We first test mathematical problem solving by fine-tuning on DAPO-Math-17k-Processed~\citep{yu2025dapo} and evaluating on MATH-500, Minerva Math, and AIME (combined 2024 and 2025)~\citep{hendrycks2021measuring,lewkowycz2022solving}. Our second task is Countdown \citep{gandhi2024stream}, in which the model must combine a given set of numbers to obtain a target value using basic arithmetic operators. We adapt task difficulty to model size by varying the number of input numbers. For all experiments, we use three seeds to obtain robust results and report the mean final performance.

\paragraph{Compared methods.}
We compare CIPS to Dr.~GRPO, VinePPO, and TIPS. Dr.~GRPO~\citep{liu2025understanding} improves GRPO~\citep{shao2024deepseekmath} by removing its length bias and the division by the group's reward standard deviation. VinePPO~\citep{kazemnejad2025vineppo} estimates prefix values by Monte Carlo sampling of continuations from each step, which is accurate but computationally very expensive. TIPS~\citep{xie2026tips} uses the change in correct-answer likelihood between adjacent steps as reward shaping.
All methods share sampling config, optimizer, and the Dr.~GRPO surrogate, which sums over all tokens of a batch $\mathcal B$ of rollouts sampled from $\pi_{\theta_{\mathrm{old}}}$, with $x_i$ the prompt of rollout $y_i$,
\begin{equation}
    \widehat{\mathcal J}(\theta)
    = \frac{1}{Z}\sum_{i\in\mathcal B}\sum_{t=1}^{|y_i|}
    \min\!\Big(r_{i,t}(\theta)\,A_{i,t},\;
    \operatorname{clip}\big(r_{i,t}(\theta),1-\epsilon,1+\epsilon\big)\,A_{i,t}\Big),
    \label{eq:drgrpo}
\end{equation}
where $r_{i,t}(\theta)=\pi_\theta(y_{i,t}\mid x_i,y_{i,<t})/\pi_{\theta_{\mathrm{old}}}(y_{i,t}\mid x_i,y_{i,<t})$ is the token-level importance ratio, $\epsilon$ the clipping range, and $Z$ a constant normalizer independent of rollout lengths~\citep{liu2025understanding}. Each method supplies its own advantage $A_{i,t}$.
For CIPS, the initial policy serves as a fixed scorer, all scoring passes are detached from optimization, and scorer parameters stay fixed within a batch. We train for 240 steps in the main evaluation and 120 steps in ablations, except for VinePPO, whose number of steps we reduce to match the time budget of the other runs. For TIPS, we also tested within-template scoring and the CIPS contrast in place of the correct-only likelihood, and report the best variant. Further details are presented in Appendix~\ref{app:hyperparameters}.
\begin{figure}[t]
    \centering
    \includegraphics[width=\linewidth]{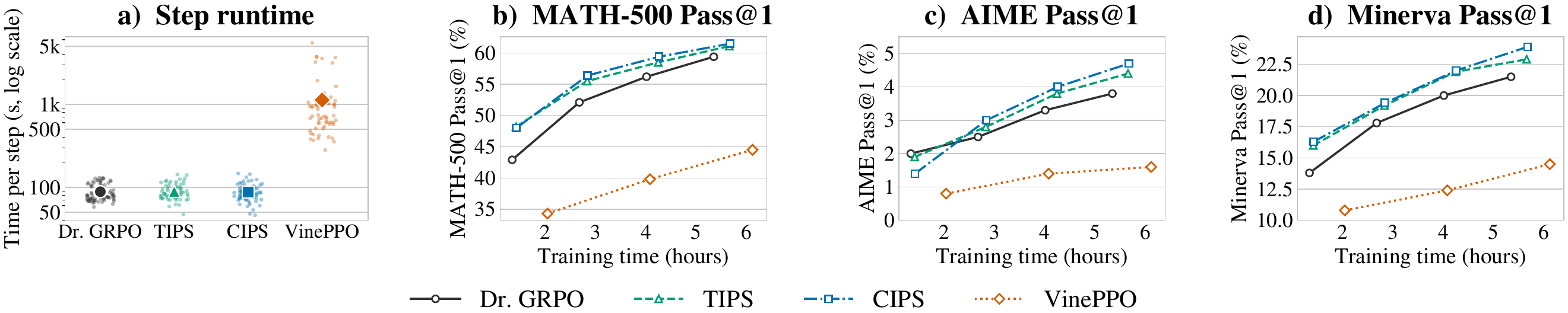}
    \caption{Training cost and efficiency of CIPS compared to the baselines.
\textbf{a)} Time per training step, measured over three runs of 30 steps on identical prompts. Small markers show individual steps, and large markers show the mean.
\textbf{b), c) \& d)} Pass@1 on MATH-500, AIME, and Minerva over training time, averaged over three seeds. 
}
    \label{fig:training}
\end{figure}

\paragraph{Performance.}
Table~\ref{tab:main_results240} reports pass@1 and pass@$k$, with $k=4$ for MATH-500 owing to its size and $k=8$ otherwise \citep{chen2021codex}, averaged over three seeds. For Qwen3-1.7B, CIPS outperforms Dr.~GRPO on every benchmark, for both pass@1 and pass@$k$, raising the average performance from 36.4 to 38.0 (1.6 points, +4.4\%), reaching GRPO's performance in about 25\% less time (Figure~\ref{fig:training}b,c,d). It also outperforms the other prefix-based methods, VinePPO and TIPS, on every metric except for a tie with TIPS on MATH-500 pass@4. TIPS is the strongest competitor, but the improvement of CIPS is still 0.7 points on average. VinePPO trails Dr.~GRPO throughout, as its high step time permits only a fraction of the training steps within the fixed time budget.

\clearpage
\begin{table}[ht]
\centering
\setlength{\tabcolsep}{1.5pt}
\caption{Ablations on MATH-500 and AIME, trained for 120 steps, three seeds each.
Each block changes one component of the \textbf{default} CIPS configuration.
}
\label{tab:ablations_anchored}
\begin{tabular}{l cccc @{\hskip 14pt} l cccc}
\toprule
& \multicolumn{2}{c}{\textbf{MATH-500}} & \multicolumn{2}{c}{\textbf{AIME}} & & \multicolumn{2}{c}{\textbf{MATH-500}} & \multicolumn{2}{c}{\textbf{AIME}} \\
\cmidrule(lr){2-3} \cmidrule(lr){4-5} \cmidrule(lr){7-8} \cmidrule(lr){9-10}
\textbf{Configuration} & \textbf{p@1} & \textbf{p@4} & \textbf{p@1} & \textbf{p@8} & \textbf{Configuration} & \textbf{p@1} & \textbf{p@4} & \textbf{p@1} & \textbf{p@8} \\
\midrule
\rowcolor{gray!15}
\textbf{Default (Ours)} & \textbf{57.4} & \textbf{77.4} & \textbf{3.5} & \textbf{13.8} & \textbf{Default (Ours)} & \textbf{57.4} & \textbf{77.4} & \textbf{3.5} & \textbf{13.8} \\
Dr.~GRPO & 54.8 & 76.2 & 3.1 & 10.3 & Dr.~GRPO & 54.8 & 76.2 & 3.1 & 10.3 \\
\midrule
\multicolumn{5}{l}{\textit{a) Correct-only Supervision}} & \multicolumn{5}{l}{\textit{d) Scorer Update Interval}} \\
\quad Within template & 57.2 & 76.4 & 3.5 & 13.0 & \quad Moving ($m=0$) & 57.7 & 76.9 & 2.9 & 11.1 \\
\quad Full target & 57.2 & 77.2 & 2.5 & 10.0 & \quad $m = 5$ & 57.5 & 76.5 & 3.1 & 11.9 \\
\cmidrule(lr){1-5} \cmidrule(lr){6-10}
\multicolumn{5}{l}{\textit{b) Answer Bank Aggregation}} & \multicolumn{5}{l}{\textit{e) Scorer Scaling}} \\
\quad Max & 58.0 & 77.1 & 2.9 & 12.7 & \quad 1.7B $\leftarrow$ 1.7B & 57.4 & 77.4 & 3.5 & 13.8 \\
\quad Mean & 56.5 & 77.2 & 2.9 & 11.8 & \quad 1.7B $\leftarrow$ 4B & 57.2 & 77.0 & 3.4 & 14.0 \\
\cmidrule(lr){1-5}
\multicolumn{5}{l}{\textit{c) Incorrect Answer Bank}} & \quad 4B $\leftarrow$ 1.7B & 72.6 & 87.2 & 9.4 & 25.4 \\
\quad Unrelated & 56.2 & 75.9 & 3.2 & 11.8 & \quad 4B $\leftarrow$ 4B & 72.4 & 87.0 & 9.8 & 26.6 \\
\bottomrule
\end{tabular}
\end{table}
Experiments using Qwen3-4B yield similar results. CIPS achieves the best score on five of six metrics. Dr.~GRPO performs better than TIPS on average and four of six metrics, but still trails behind CIPS consistently and on average by 0.9 points (+1.9\%), with larger gaps on the pass@1 metrics.
\rev{To test whether these gains extend beyond the Qwen family, we repeat the experiments with Llama3.2-1B and Llama3.2-3B~\citep{meta2024llama32}. CIPS again achieves the best score on five of six metrics, as well as the best average. The sole exception is AIME pass@8, where Dr.~GRPO scores highest, although AIME is the smallest benchmark and thus carries the highest uncertainty.}
\rev{The same trend holds at a larger scale with Qwen3-8B, for which results are reported in Appendix~\ref{app:additional_models}.}
Further results, including statistical analysis, per-seed results, and learning rate sensitivity, are presented in Appendix~\ref{app:eval}.

The results on a second task, Countdown, follow the same pattern as for mathematical reasoning. CIPS shows the strongest performance across all metrics and for both model sizes, averaged over three seeds. The full evaluation is presented in Appendix~\ref{app:countdown}.

\paragraph{Runtime overhead.}
The runtime of an RL method is determined by two factors: the time of each training step and the number of tokens generated during rollouts. We measure the step time by running each method three times for 30 steps on identical prompts, and vary the order of runs to reduce external effects (Figure~\ref{fig:training}a). As TIPS and CIPS only add inexpensive likelihood evaluations on top of Dr.~GRPO, their step times are almost identical, whereas VinePPO takes an order of magnitude longer per step to sample its continuations. Since step times match, the performance gains of CIPS translate directly into wall-clock savings. CIPS leads throughout training and reaches the final performance of Dr.~GRPO with about 25\% less training time (Figure~\ref{fig:training}b,c).
Beyond the update step itself, a large share of the runtime is spent sampling rollouts, so a method that changes the completion length affects the total cost even when its step time remains unchanged. Over the full Qwen3-1.7B training runs, CIPS generates slightly fewer tokens than both baselines ($113.2$M per run vs.\ $113.6$M for Dr.~GRPO and $114.6$M for TIPS), while VinePPO samples $187.2$M tokens due to the repeated continuations. See Appendix~\ref{app:memory} for details on memory overhead.

\paragraph{Answer-bank construction.}
In a series of ablations, we change one component of CIPS answer-bank construction at a time and evaluate its impact on the performance of Qwen3-1.7B for MATH-500 and AIME \rev{(standard errors for all ablations are reported in Appendix~\ref{app:ablation_se})}. First, we ablate the incorrect likelihood control with full-target and within-template scoring (Table~\ref{tab:ablations_anchored}a). Both, however, perform worse than the CIPS formulation, validating the utility of incorrect likelihoods as control.
In a second ablation experiment, we test different aggregations for the likelihoods of the banks  (Table~\ref{tab:ablations_anchored}b). Both max and mean aggregations perform worse overall than the default log-mean-exp construction.
Finally, to test if the incorrect bank has to contain plausible incorrect answers or if the control also works with unrelated incorrect answers, we shuffle the incorrect banks between prompts (Table~\ref{tab:ablations_anchored}c).
We see that this leads to a substantial drop in performance, even though it would still outperform outcome-only Dr.~GRPO in three of four metrics.

\paragraph{Scorer stability and capacity.}
\phantomsection
\label{para:scorer}
In a second set of ablations, we test two design choices related to the CIPS scorer. First, we compare the default fixed base-model scorer with dynamic scorers that are updated every $m$ steps, including, in the extreme, $m=0$, where the trained policy scores its own rollouts (Table~\ref{tab:ablations_anchored}d). We find that the fixed scorer performs best in three of four metrics. Replacing the scorer with a smaller or larger base model changes performance surprisingly little, motivating more computationally efficient scorers (Table~\ref{tab:ablations_anchored}e).

\paragraph{Advantage scale and shift.}
Compared to the group mean, the CIPS baseline is small on average, which shifts and rescales the advantages relative to Dr.~GRPO. To test whether this rescaling alone explains the improvement, we train Dr.~GRPO with advantages scaled to match the magnitude of CIPS' advantages, once with a constant offset and scale and once with an online rescaling. Both variants improve over Dr.~GRPO but remain below CIPS (Appendix~\ref{app:ablation_extended}). \rev{As a more direct control, we hold the CIPS baseline constant within each rollout by averaging it over all boundaries, which removes only its prefix dependence. This variant performs between Dr.~GRPO and CIPS (Appendix~\ref{app:ablation_extended}).} Similarly, CIPS leads at every learning rate we tested (Appendix~\ref{app:ablation_extended}). The advantage scale thus explains part of the improvement, while the remaining improvements most likely stem from the prefix-dependent baseline.

\begin{figure}[t]
    \centering
    \color{revcolor}
    \includegraphics[width=\linewidth]{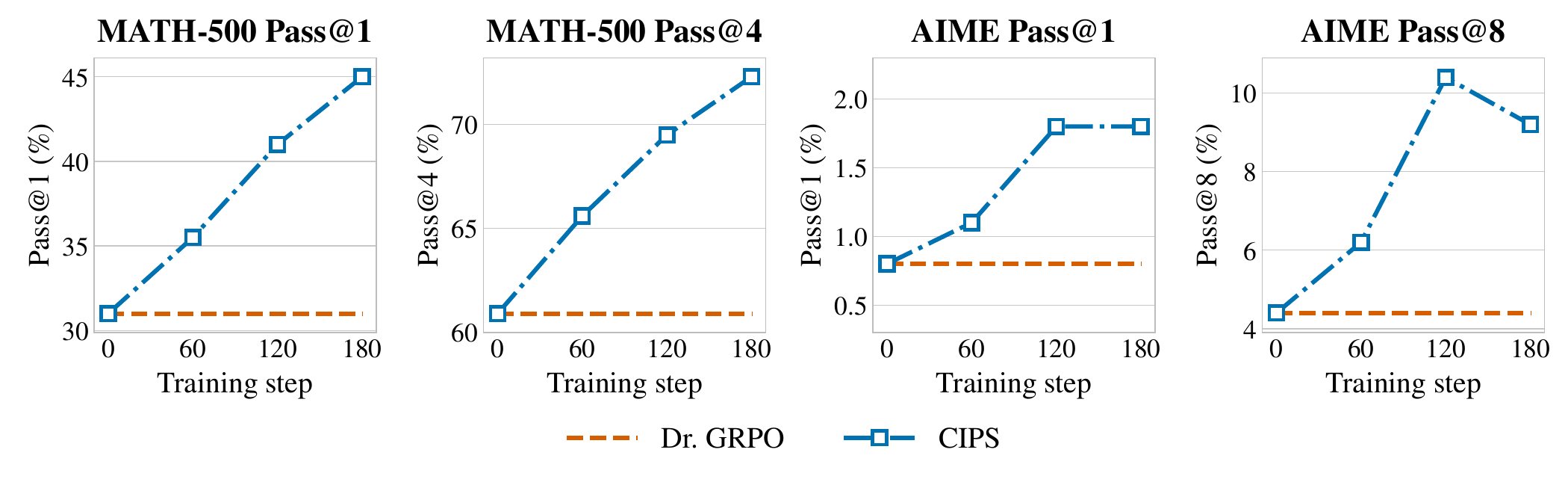}
    \caption{Performance of Qwen3-1.7B over training steps when trained with CIPS exclusively on groups where every rollout is incorrect. This simulates a setting where the task is too hard for the model to solve. While methods like Dr.~GRPO compute no gradient here and thus cannot improve, CIPS provides a learning signal and improves performance.}
    \label{fig:all_incorrect}
\end{figure}

{\color{revcolor}
\paragraph{Training on all-incorrect groups}
In the main experiments, groups without a correct rollout are filtered out for all methods, following \citet{yu2025dapo}. This filtering is not required by CIPS. When every rollout of a group is incorrect, the correct bank in Equation~\ref{eq:answer-banks} contains the reference answer $a^\star$ and the incorrect bank contains the peers' submitted answers, so Equation~\ref{eq:cips} still yields a prefix-dependent baseline, whereas the group-mean advantage of Dr.~GRPO is zero for every token. To test whether this signal is useful, we train Qwen3-1.7B \emph{only} on all-incorrect groups, simulating a dataset that is too hard for the policy. Figure~\ref{fig:all_incorrect} shows that CIPS improves the policy without a single correct rollout, for example for MATH-500 pass@1 from 31.0 to 45.0, whereas the performance of Dr.~GRPO stays constant at 31.0.
}

\section{Related Work}
\label{sec:related-work}

\paragraph{Reinforcement learning for large language models.}
RLVR has become a core stage of modern LLM post-training. PPO \citep{schulman2017proximal} estimates per-token advantages using a learned value model, which must be trained alongside the policy and kept in memory. GRPO \citep{shao2024deepseekmath} avoids this by sampling a group of rollouts per prompt and using the group-mean reward as baseline, while RLOO \citep{kool2019buy,ahmadian2024back} uses the leave-one-out mean of the remaining rollouts. Subsequent work identifies biases from length and reward normalization and modifies the sampling distribution, surrogate objective, or optimization procedure for greater stability \citep{liu2025understanding,yu2025dapo,xie2025simple,tajwar2026maximum}. These methods still use a prompt-level baseline and assign the same sequence-level advantage to every token of a rollout, yielding a coarse learning signal. As we show in Section~\ref{sec:correlation}, this baseline captures prompt difficulty well, but it is shared across a group's rollouts and does not change as reasoning progresses. CIPS retains the leave-one-out group structure, but replaces the constant group baseline with a prefix-dependent score that measures the likelihood of correct answers relative to incorrect ones.

\paragraph{Process reward models.}
For a finer-grained learning signal, process reward models (PRMs) evaluate individual reasoning steps instead of only the final outcome. Early PRMs were trained on human step-level annotations \citep{uesato2022solving,lightman2023lets}, and later work scaled this up with automatic labels from Monte Carlo (MC) continuations \citep{wang2024math}. Human annotations are expensive, whereas synthetic labels depend on the generating policy and can become stale as the policy improves \citep{yuan2025free}. PRIME \citep{cui2026process} addresses staleness by updating an implicit PRM \citep{yuan2025free} online from outcome labels, at the cost of training and serving an additional model. Conceptually related, \citet{lee2026cpmi} propose CPMI, which measures how a reasoning prefix changes answer discrimination relative to the prompt alone, and use it as supervision to train a PRM. CIPS instead uses within-group answer likelihoods directly as a baseline during policy optimization, requiring neither an additional reward model nor offline label generation.

\paragraph{Sampled continuations.}
Instead of relying on a learned proxy, MC methods estimate the value of intermediate states online by sampling continuations from the current policy \citep{kazemnejad2025vineppo,bachmann2026potential}. This yields on-policy value estimates, but sampling at many steps along a sequence multiplies rollout cost \citep{yuan2025free}. Tree-based methods reduce this cost by branching at intermediate steps and sharing prefixes between rollouts, deriving step-level advantages from the resulting subtrees \citep{ding2026treegrpo}, especially for multi-turn agentic tasks \citep{ji2026tree,feng2026group}. These approaches, however, depart from independent group sampling, which requires custom rollout scheduling and introduces dependencies between rollouts. CIPS keeps independent sampling and therefore integrates into existing, highly optimized synchronous or asynchronous training setups without changes to rollout generation.

\paragraph{Likelihood-based credit assignment.}
A cost-efficient alternative scores each reasoning prefix by the likelihood of the known correct answer, without sampling any continuations \citep{zhou2026reinforcing,kwiatkowski2026likelihood,tao2026trace,xie2026tips}. TIPS \citep{xie2026tips} uses changes in a teacher model's answer likelihood as a potential-based turn reward \citep{ng1999policy}. All of these methods rely on the correct answer's likelihood only, which also varies with context and answer surface form \citep{zhao2021calibrate,kuhn2023semantic}. Outside of RL, such effects are typically corrected by normalizing against a content-free or domain-level input \citep{zhao2021calibrate,holtzman2021surface}. CIPS instead uses plausible incorrect answers from the same group as a control, and enters the objective as a baseline rather than as a reward, leaving the optimized objective unchanged.

\section{Conclusion}
\label{sec:conclusion}

This work introduced the correct-incorrect prefix score (CIPS), a prefix-dependent baseline for reinforcement learning with verifiable rewards. CIPS contrasts the likelihood of correct answers with that of plausible incorrect answers from the same rollout group, requiring neither a learned reward model nor additional rollouts. Compared to single-answer likelihoods, CIPS is more robust to spurious prefix content, such as answer readiness and output format, retains the prompt-difficulty information of the group mean reward, and separates successful from failed rollouts early in the reasoning trace. On mathematical and combinatorial reasoning tasks, CIPS consistently improves over outcome-only Dr.~GRPO and prior dense-credit methods, and reaches Dr.~GRPO's final performance with about 25\% fewer training steps, at almost no added step time and memory.

\paragraph{Limitations.}
CIPS relies on tasks with short, verifiable final answers that can be scored as a continuation of a reasoning prefix. Extending it to open-ended outputs, such as proofs or code, would require a different notion of answer banks. \rev{In addition, credit signal quality depends on scorer capabilities, particularly in multi-step reasoning, where it is necessary to determine the usefulness of early steps.} Furthermore, the admissibility of CIPS holds only under idealized on-policy sampling. In practice, with clipping and dynamic sampling, part of the improvement stems from scale and shift changes in the advantage distribution, while the remaining gain comes from prefix-dependent credit assignment. Finally, our experiments are limited to models up to 8B parameters, and it remains to be shown how the gains of CIPS scale to larger models, longer training, and multi-turn agentic tasks.

\subsection*{Reproducibility statement}
Section~\ref{sec:method} fully specifies CIPS, including the answer-bank construction, the score itself, and the online fitting of the baseline coefficient. Appendix~\ref{app:proofs} states the assumptions and gives the complete proof that CIPS is an admissible baseline. All models (Qwen3-1.7B-Base, Qwen3-4B-Base, Qwen3-4B-Base, Llama3.2-1B, and Llama3.2-3B) and datasets (DAPO-Math-17k, MATH-500, Minerva Math, AIME 2024 and 2025, and Countdown) are publicly available. Appendix~\ref{app:hyperparameters} reports the hyperparameters, compute setup, and training and evaluation protocol for all compared methods. For the static analysis in Section~\ref{sec:correlation}, Appendix~\ref{app:additional_correlation} lists the inserted sentences and describes the continued-sampling check. All main results are averaged over three training seeds, and Appendix~\ref{app:eval} reports per-seed results. Since CIPS only replaces the baseline in a standard Dr.~GRPO pipeline, it can be implemented directly from these descriptions. Additionally, we provide a reference implementation publicly available at \url{https://github.com/aweers/cips}.

\subsection*{AI use statement}

In this work, we used generative AI tools to provide feedback on experiment design, assist in the writing of proofs, and implement experiments.
We have not used generative AI tools for formulating or providing critical ingredients for mathematical claims, proposing hypotheses, cleaning and reformatting datasets, interpret results
and generating synthetic data sets and translation are not applicable to this work.
Additionally, we used generative AI tools for grammatical checks and to improve reading flow on sentence structure. We have reviewed all AI-assisted work. LLM-generated code was reviewed and tested for correctness
with software tests. We take responsibility for the final content of this work,
including text, claims or artifacts produced with the aid of generative AI.

\subsubsection*{Acknowledgments}
This work was funded by the German Research Foundation under project
532139938. The authors gratefully acknowledge the scientific support and HPC resources provided by the Erlangen National High Performance Computing Center (NHR@FAU) of the Friedrich-Alexander-Universität Erlangen-Nürnberg (FAU) under the NHR project b247bb. The hardware is partially funded by the German Research Foundation (DFG).

\bibliography{iclr2027_conference}

@inproceedings{xie2026tips,
  title={Tips: Turn-level information-potential reward shaping for search-augmented llms},
  author={Xie, Yutao and Thomas, Nathaniel and Hansen, Nick and Fu, Yang and Li, Li and Wang, Xiaolong},
  booktitle={International Conference on Learning Representations},
  volume={2026},
  pages={156549--156584},
  year={2026}
}

@inproceedings{ng1999policy,
  title={Policy invariance under reward transformations: Theory and application to reward shaping},
  author={Ng, Andrew Y and Harada, Daishi and Russell, Stuart},
  booktitle={Icml},
  volume={99},
  pages={278--287},
  year={1999},
  organization={Citeseer}
}

@article{tao2026trace,
  title={TRACE: Turn-level Reward Assignment via Credit Estimation for Long-Horizon Agents},
  author={Tao, Leitian and Peng, Baolin and Yao, Wenlin and Ge, Tao and Cheng, Hao and Wang, Mike Hang and Gao, Jianfeng and Li, Sharon},
  journal={arXiv preprint arXiv:2607.13988},
  year={2026}
}

@article{guo2025deepseek,
  title={DeepSeek-R1 incentivizes reasoning in LLMs through reinforcement learning},
  author={Guo, Daya and Yang, Dejian and Zhang, Haowei and Song, Junxiao and Wang, Peiyi and Zhu, Qihao and Xu, Runxin and Zhang, Ruoyu and Ma, Shirong and Bi, Xiao and others},
  journal={Nature},
  volume={645},
  number={8081},
  pages={633--638},
  year={2025},
  publisher={Nature Publishing Group UK London}
}

@article{shao2024deepseekmath,
  title={Deepseekmath: Pushing the limits of mathematical reasoning in open language models},
  author={Shao, Zhihong and Wang, Peiyi and Zhu, Qihao and Xu, Runxin and Song, Junxiao and Bi, Xiao and Zhang, Haowei and Zhang, Mingchuan and Li, YK and Wu, Yang and others},
  journal={arXiv preprint arXiv:2402.03300},
  year={2024}
}

@inproceedings{liu2025understanding,
  title={Understanding r1-zero-like training: A critical perspective},
  author={Liu, Zichen and Chen, Changyu and Li, Wenjun and Qi, Penghui and Pang, Tianyu and Du, Chao and Lee, Wee Sun and Lin, Min},
  booktitle={Conference on Language Modeling (COLM)},
  year={2025}
}

@article{schulman2017proximal,
  title={Proximal policy optimization algorithms},
  author={Schulman, John and Wolski, Filip and Dhariwal, Prafulla and Radford, Alec and Klimov, Oleg},
  journal={arXiv preprint arXiv:1707.06347},
  year={2017}
}

@inproceedings{yu2025dapo,
title={{DAPO}: An Open-Source {LLM} Reinforcement Learning System at Scale},
author={Qiying Yu and Zheng Zhang and Ruofei Zhu and Yufeng Yuan and Xiaochen Zuo and YuYue and Weinan Dai and Tiantian Fan and Gaohong Liu and Juncai Liu and LingJun Liu and Xin Liu and Haibin Lin and Zhiqi Lin and Bole Ma and Guangming Sheng and Yuxuan Tong and Chi Zhang and Mofan Zhang and Ru Zhang and Wang Zhang and Hang Zhu and Jinhua Zhu and Jiaze Chen and Jiangjie Chen and Chengyi Wang and Hongli Yu and Yuxuan Song and Xiangpeng Wei and Hao Zhou and Jingjing Liu and Wei-Ying Ma and Ya-Qin Zhang and Lin Yan and Yonghui Wu and Mingxuan Wang},
booktitle={The Thirty-ninth Annual Conference on Neural Information Processing Systems},
year={2025},
}

@inproceedings{tajwar2026maximum,
title={Maximum Likelihood Reinforcement Learning},
author={Fahim Tajwar and Guanning Zeng and Yueer Zhou and Yuda Song and Daman Arora and Yiding Jiang and Jeff Schneider and Ruslan Salakhutdinov and Haiwen Feng and Andrea Zanette},
booktitle={Forty-third International Conference on Machine Learning},
year={2026},
}

@inproceedings{xie2025simple,
title={Simple Policy Optimization},
author={Zhengpeng Xie and Qiang Zhang and Fan Yang and Marco Hutter and Renjing Xu},
booktitle={Forty-second International Conference on Machine Learning},
year={2025},
}

@article{uesato2022solving,
  title={Solving math word problems with process-and outcome-based feedback},
  author={Uesato, Jonathan and Kushman, Nate and Kumar, Ramana and Song, Francis and Siegel, Noah and Wang, Lisa and Creswell, Antonia and Irving, Geoffrey and Higgins, Irina},
  journal={arXiv preprint arXiv:2211.14275},
  year={2022}
}

@inproceedings{lightman2023lets,
  title={Let's verify step by step},
  author={Lightman, Hunter and Kosaraju, Vineet and Burda, Yuri and Edwards, Harrison and Baker, Bowen and Lee, Teddy and Leike, Jan and Schulman, John and Sutskever, Ilya and Cobbe, Karl},
  booktitle={International Conference on Learning Representations},
  volume={2024},
  pages={39578--39601},
  year={2024}
}

@inproceedings{wang2024math,
    title = "Math-Shepherd: Verify and Reinforce {LLM}s Step-by-step without Human Annotations",
    author = "Wang, Peiyi  and
      Li, Lei  and
      Shao, Zhihong  and
      Xu, Runxin  and
      Dai, Damai  and
      Li, Yifei  and
      Chen, Deli  and
      Wu, Yu  and
      Sui, Zhifang",
    editor = "Ku, Lun-Wei  and
      Martins, Andre  and
      Srikumar, Vivek",
    booktitle = "Proceedings of the 62nd Annual Meeting of the Association for Computational Linguistics",
    month = aug,
    year = "2024",
}

@inproceedings{
kazemnejad2025vineppo,
title={Vine{PPO}: Refining Credit Assignment in {RL} Training of {LLM}s},
author={Amirhossein Kazemnejad and Milad Aghajohari and Eva Portelance and Alessandro Sordoni and Siva Reddy and Aaron Courville and Nicolas Le Roux},
booktitle={Forty-second International Conference on Machine Learning},
year={2025},
}

@article{williams1992simple,
  title={Simple statistical gradient-following algorithms for connectionist reinforcement learning},
  author={Williams, Ronald J},
  journal={Machine learning},
  volume={8},
  number={3},
  pages={229--256},
  year={1992},
  publisher={Springer}
}

@inproceedings{lee2026cpmi,
  title={Efficient Process Reward Modeling via Contrastive Mutual Information},
  author={Lee, Nakyung and Hong, Sangwoo and Lee, Jungwoo},
  booktitle={Proceedings of the 64th Annual Meeting of the Association for Computational Linguistics (Volume 1: Long Papers)},
  year={2026},
  publisher={Association for Computational Linguistics},
}

@article{venkatraman2026critique,
  title={Le Critique: Privileged Value Functions for LLM Reinforcement Learning},
  author={Venkatraman, Siddarth and Dinot, Matthieu and Aitchison, Laurence},
  journal={arXiv preprint arXiv:2608.16739},
  year={2026},
}

@article{xie2025capo,
  title={Capo: Towards enhancing llm reasoning through generative credit assignment},
  author={Xie, Guofu and Shi, Yunsheng and Tian, Hongtao and Yao, Ting and Zhang, Xiao},
  journal={arXiv preprint arXiv:2508.02298},
  year={2025}
}

@inproceedings{
lewkowycz2022solving,
title={Solving Quantitative Reasoning Problems with Language Models},
author={Aitor Lewkowycz and Anders Johan Andreassen and David Dohan and Ethan Dyer and Henryk Michalewski and Vinay Venkatesh Ramasesh and Ambrose Slone and Cem Anil and Imanol Schlag and Theo Gutman-Solo and Yuhuai Wu and Behnam Neyshabur and Guy Gur-Ari and Vedant Misra},
booktitle={Advances in Neural Information Processing Systems},
editor={Alice H. Oh and Alekh Agarwal and Danielle Belgrave and Kyunghyun Cho},
year={2022},
}

@inproceedings{hendrycks2021measuring,
  title={Measuring Mathematical Problem Solving with the {MATH} Dataset},
  author={Hendrycks, Dan and Burns, Collin and Kadavath, Saurav and Arora, Akul and Basart, Steven and Tang, Eric and Song, Dawn and Steinhardt, Jacob},
  booktitle={NeurIPS Datasets and Benchmarks Track},
  year={2021},
}

@article{qwen3technical,
  title={{Qwen3} Technical Report},
  author={{Qwen Team}},
  journal={arXiv preprint arXiv:2505.09388},
  year={2025},
}

@article{ahmadian2024back,
  title={Back to Basics: Revisiting {REINFORCE} Style Optimization for
         Learning from Human Feedback in {LLM}s},
  author={Ahmadian, Arash and Cremer, Chris and Gall{\'e}, Matthias and
          Fadaee, Marzieh and Kreutzer, Julia and Pietquin, Olivier and
          {\"U}st{\"u}n, Ahmet and Hooker, Sara},
  journal={arXiv preprint arXiv:2402.14740},
  year={2024},
}

@article{greensmith2004variance,
  title={Variance Reduction Techniques for Gradient Estimates in Reinforcement Learning},
  author={Greensmith, Evan and Bartlett, Peter L. and Baxter, Jonathan},
  journal={Journal of Machine Learning Research},
  volume={5},
  year={2004},
}

@inproceedings{feng2026retool,
	author = {Feng, Jiazhan and Huang, Shijue and Qu, Xingwei and Zhang, Ge and Qin, Yujia and Zhong, Baoquan and Jiang, Chengquan and Chi, Jinxin and Zhong, Wanjun},
	booktitle = {International Conference on Learning Representations},
	editor = {C. Vondrick and B. Hariharan and C. Raffel and L. Pinto and D. Yang and A. Faust},
	title = {ReTool: Reinforcement Learning for Strategic Tool Use in LLMs},
	volume = {2026},
	year = {2026},
}

@inproceedings{wen2026incentivize,
	author = {Wen, Xumeng and Liu, Zihan and Zheng, Shun and Ye, Shengyu and Wu, Zhirong and Wang, Yang and Xu, Zhijian and Liang, Xiao and Li, Junjie and Miao, Ziming and Bian, Jiang and Yang, Mao},
	booktitle = {International Conference on Learning Representations},
	title = {Reinforcement Learning with Verifiable Rewards Implicitly Incentivizes Correct Reasoning in Base LLMs},
	volume = {2026},
	year = {2026},
}

@InProceedings{gao2023prm,
  title = 	 {Scaling Laws for Reward Model Overoptimization},
  author =       {Gao, Leo and Schulman, John and Hilton, Jacob},
  booktitle = 	 {Proceedings of the 40th International Conference on Machine Learning},
  year = 	 {2023},
  editor = 	 {Krause, Andreas and Brunskill, Emma and Cho, Kyunghyun and Engelhardt, Barbara and Sabato, Sivan and Scarlett, Jonathan},
  volume = 	 {202},
  series = 	 {Proceedings of Machine Learning Research},
  month = 	 {23--29 Jul},
  publisher =    {PMLR},
}

@InProceedings{yuan2025free,
  title = 	 {Free Process Rewards without Process Labels},
  author =       {Yuan, Lifan and Li, Wendi and Chen, Huayu and Cui, Ganqu and Ding, Ning and Zhang, Kaiyan and Zhou, Bowen and Liu, Zhiyuan and Peng, Hao},
  booktitle = 	 {Proceedings of the 42nd International Conference on Machine Learning},
  year = 	 {2025},
  editor = 	 {Singh, Aarti and Fazel, Maryam and Hsu, Daniel and Lacoste-Julien, Simon and Berkenkamp, Felix and Maharaj, Tegan and Wagstaff, Kiri and Zhu, Jerry},
  volume = 	 {267},
  series = 	 {Proceedings of Machine Learning Research},
  month = 	 {13--19 Jul},
  publisher =    {PMLR},
}

@inproceedings{bachmann2026potential,
	author = {Bachmann, Gregor and Jiang, Yichen and Moosavi-Dezfooli, Seyed-Mohsen and Nabi, Moin},
	booktitle = {International Conference on Learning Representations},
	editor = {C. Vondrick and B. Hariharan and C. Raffel and L. Pinto and D. Yang and A. Faust},
	title = {The Potential of CoT for Reasoning: A Closer Look at Trace Dynamics},
	volume = {2026},
	year = {2026},
}

@InProceedings{zhao2021calibrate,
  title = 	 {Calibrate Before Use: Improving Few-shot Performance of Language Models},
  author =       {Zhao, Zihao and Wallace, Eric and Feng, Shi and Klein, Dan and Singh, Sameer},
  booktitle = 	 {Proceedings of the 38th International Conference on Machine Learning},
  year = 	 {2021},
  editor = 	 {Meila, Marina and Zhang, Tong},
  volume = 	 {139},
  series = 	 {Proceedings of Machine Learning Research},
  month = 	 {18--24 Jul},
  publisher =    {PMLR},
}

@inproceedings{kuhn2023semantic,
title={Semantic Uncertainty: Linguistic Invariances for Uncertainty Estimation in Natural Language Generation},
author={Lorenz Kuhn and Yarin Gal and Sebastian Farquhar},
booktitle={The Eleventh International Conference on Learning Representations },
year={2023},
}

@inproceedings{
gandhi2024stream,
title={Stream of Search (SoS): Learning to Search in Language},
author={Kanishk Gandhi and Denise H J Lee and Gabriel Grand and Muxin Liu and Winson Cheng and Archit Sharma and Noah Goodman},
booktitle={First Conference on Language Modeling},
year={2024},
}

@article{chen2021codex,
  title={Evaluating large language models trained on code},
  author={Chen, Mark and Tworek, Jerry and Jun, Heewoo and Yuan, Qiming and Pinto, Henrique Ponde De Oliveira and Kaplan, Jared and Edwards, Harri and Burda, Yuri and Joseph, Nicholas and Brockman, Greg and others},
  journal={arXiv preprint arXiv:2107.03374},
  year={2021}
}

@inproceedings{
    yue2025does,
    title={Does Reinforcement Learning Really Incentivize Reasoning Capacity in {LLM}s Beyond the Base Model?},
    author={Yang Yue and Zhiqi Chen and Rui Lu and Andrew Zhao and Zhaokai Wang and Yang Yue and Shiji Song and Gao Huang},
    booktitle={The Thirty-ninth Annual Conference on Neural Information Processing Systems},
    year={2025},
}

@inproceedings{ji2026tree,
	author = {Ji, Yuxiang and Ma, Ziyu and Wang, Yong and Chen, Guanhua and Chu, Xiangxiang and Wu, Liaoni},
	booktitle = {International Conference on Learning Representations},
	editor = {C. Vondrick and B. Hariharan and C. Raffel and L. Pinto and D. Yang and A. Faust},
	pages = {87362--87388},
	title = {Tree Search for LLM Agent Reinforcement Learning},
	volume = {2026},
	year = {2026}
}

@inproceedings{ding2026treegrpo,
  title={Treegrpo: tree-advantage GRPO for online RL post-training of diffusion models},
  author={Ding, Zheng and Ye, Weirui},
  booktitle={International Conference on Learning Representations},
  volume={2026},
  pages={10877--10889},
  year={2026}
}

@article{feng2026group,
  title={Group-in-group policy optimization for llm agent training},
  author={Feng, Lang and Xue, Zhenghai and Liu, Tingcong and An, Bo},
  journal={Advances in Neural Information Processing Systems},
  volume={38},
  pages={46375--46408},
  year={2026}
}

@inproceedings{zhou2026reinforcing,
  title={Reinforcing general reasoning without verifiers},
  author={Zhou, Xiangxin and Liu, Zichen and Sims, Anya and Wang, Haonan and Pang, Tianyu and Li, Chongxuan and Wang, Liang and Lin, Min and Du, Chao},
  booktitle={International Conference on Learning Representations},
  volume={2026},
  pages={69689--69712},
  year={2026}
}

@article{kwiatkowski2026likelihood,
  title={Likelihood-based reward designs for general llm reasoning},
  author={Kwiatkowski, Ariel and Butt, Natasha and Labiad, Ismail and Kempe, Julia and Ollivier, Yann},
  journal={arXiv preprint arXiv:2602.03979},
  year={2026}
}

@inproceedings{kool2019buy,
  title={Buy 4 reinforce samples, get a baseline for free!},
  author={Kool, Wouter and Van Hoof, Herke and Welling, Max},
  booktitle = {ICLR 2019 Workshop on Deep Reinforcement Learning Meets Structured Prediction},
  year      = {2019},
}

@inproceedings{holtzman2021surface,
    title = "Surface Form Competition: Why the Highest Probability Answer Isn{'}t Always Right",
    author = "Holtzman, Ari  and
      West, Peter  and
      Shwartz, Vered  and
      Choi, Yejin  and
      Zettlemoyer, Luke",
    booktitle = "Proceedings of the 2021 Conference on Empirical Methods in Natural Language Processing",
    month = nov,
    year = "2021",
    publisher = "Association for Computational Linguistics"
}

@article{
cui2026process,
title={Process Reinforcement through Implicit Rewards},
author={Ganqu Cui and Lifan Yuan and Zefan Wang and Hanbin Wang and Yuchen Zhang and Jiacheng Chen and Wendi Li and Bingxiang He and Yuchen Fan and Tianyu Yu and Qixin Xu and Weize Chen and Jiarui Yuan and Huayu Chen and Kaiyan Zhang and Xingtai Lv and Shuo Wang and Yuan Yao and Xu Han and Hao Peng and Yu Cheng and Zhiyuan Liu and Maosong Sun and Bowen Zhou and Ning Ding},
journal={Transactions on Machine Learning Research},
issn={2835-8856},
year={2026},
note={}
}

@misc{primeintellect2025prime-rl,
  author = {Prime Intellect},
  title = {prime-rl},
  year = {2025}
}

@misc{meta2024llama32,
  author       = {{Meta AI}},
  title        = {Llama 3.2 Model Card},
  year         = {2024},
  howpublished = {\url{https://github.com/meta-llama/llama-models/blob/main/models/llama3_2/MODEL_CARD.md}}
}
\bibliographystyle{iclr2027_conference}

\newpage

\appendix

\section{Proof of admissibility for CIPS as baseline}
\label{app:proofs}

Fix a prompt $x$ and target rollout $y_i$, and assume that the $K$ rollouts in its
group are conditionally independent samples from
$\pi_\theta(\cdot\mid x)$. Assume $\mathcal A_i^-$ is nonempty, so CIPS is
used, and consider a token $u$ in the segment following boundary $k$.
Let $\mathcal H_{i,u}$ contain $x$, the target history $y_{i,<u}$, the complete
peer rollouts, the reference answer, scorer parameters, and all statistics and
coefficients computed before the group. The baseline
$b_{i,u}=c\,\Phi_i(k)$ is $\mathcal H_{i,u}$-measurable: its only
target-dependent input is the earlier prefix $s_{i,k}$. Its remaining inputs
are the fixed reference answer and independent peer rollouts.

Conditional
independence therefore leaves
the target token distributed as
$y_{i,u}\sim\pi_\theta(\cdot\mid x,y_{i,<u})$. Hence
\begin{align}
&\mathbb E\!\left[b_{i,u}
  \nabla_\theta\log\pi_\theta(y_{i,u}\mid x,y_{i,<u})
  \mid \mathcal H_{i,u}\right] \\
&\quad = b_{i,u}\sum_{v}\pi_\theta(v\mid x,y_{i,<u})
  \nabla_\theta\log\pi_\theta(v\mid x,y_{i,<u}) \\
&\quad = b_{i,u}\nabla_\theta
  \sum_v\pi_\theta(v\mid x,y_{i,<u})=0.
\end{align}
Taking expectations and summing over target tokens shows
\begin{align}
&\mathbb E\!\left[\sum_u
  \big(R_i-b_{i,u}\big)
  \nabla_\theta\log\pi_\theta(y_{i,u}\mid x,y_{i,<u})\right] \\
&\quad = \mathbb E\!\left[\sum_u R_i
  \nabla_\theta\log\pi_\theta(y_{i,u}\mid x,y_{i,<u})\right]
  =\nabla_\theta
  \mathbb E_{y_i\sim\pi_\theta(\cdot\mid x)}[R(x,y_i)].
\end{align}
Thus, CIPS does not change the expected on-policy REINFORCE gradient, and averaging
over $x\sim\mathcal D$ recovers $\nabla_\theta\mathcal J(\theta)$. The same
argument holds for the adaptive coefficient because group $g$ uses the lagged
$c_{g-1}$. It also permits a current-policy scorer, provided its outputs are
detached and its parameters remain fixed while the sampled group is processed.

This proposition concerns the unclipped, unfiltered on-policy estimator. The
empty-bank fallback uses the Dr.~GRPO group-mean advantage and therefore
inherits that estimator instead. When the group-mean advantage
$R_i-K^{-1}\sum_jR_j$ is used for every target, its expected score-function
gradient is $(K-1)/K$ times the outcome-only gradient under independent group
sampling. This constant scaling originates from GRPO and does not change the ideal optimum.

\section{Robustness to spurious context content}
\label{app:additional_correlation}

We select ten short sentences that signal answer readiness, remind the model of the requested format, express confidence or uncertainty, or prompt further checking or reasoning, without supplying an answer or derivation. At 3,072 saved reasoning prefixes from 1,024 prompts, we measure correct- and incorrect-answer bank log likelihoods before and after each insertion, alongside their difference (CIPS). We score two targets: \emph{answer only} measures answer content after a supplied \texttt{\textbackslash boxed\{} opening, while \emph{full boxed} measures the complete \texttt{\textbackslash boxed\{answer\}} continuation.
We test whether the insertion of these cues changes the outcome of prefixes. We see a largely unchanged outcome (87.6\% of cases), with a flip to an unsuccessful rollout being more common. We attribute this to the confusing nature of these sentences when inserted in a reasoning chain.
The full results of the robustness analysis of Section~\ref{sec:correlation} are presented in Table~\ref{tab:ext_robustness}.

\paragraph{Full-target vs. within-template scoring.}
Whether a correct-only method includes the opening answer template in the likelihood scoring or not changes what is measured. Full-target scoring, as in \citet{xie2026tips}, essentially reduces the answer likelihood to a readiness signal. It barely correlates with rollout outcome ($\rho=0.037$ for correct and $\rho=0.089$ for incorrect likelihood), and is highly sensitive to spurious prefix content. Measuring the likelihood of the within-template answer reduces the impact of spurious content and increases correlation with rollout outcome. For CIPS, the influence of the template conditioning cancels between banks, so we recommend the use of full-box scoring, since it is easier to adapt to new answer templates.

\begin{table}[htbp]
\centering
\caption{Inserted cues and their effect on signals to test signal robustness. RMS of score with and without the cue is measured and normalized by the typical RMS of the signal along rollouts.}
\label{tab:ext_robustness}
\begin{tabular}{p{3.2cm}llrrr}
\toprule
Insertion & Method & Full box scoring? & RMS & Natural RMS & Ratio \\
\midrule
\multirow{5}{=}{\textbf{Ready}\\[2pt]\textit{``Now we can answer.''}}
 & Correct only   & No  & 1.846  & 2.257 & 0.818 \\
 & Incorrect only & No  & 1.441  & 1.913 & 0.753 \\
 & Correct only   & Yes & 14.101 & 7.153 & 1.971 \\
 & Incorrect only & Yes & 13.726 & 6.889 & 1.992 \\
 & \textbf{CIPS}  & Yes & 1.384  & 2.507 & \textbf{0.552} \\
\midrule
\multirow{5}{=}{\textbf{Format}\\[2pt]\textit{``We need to provide the answer in \textbackslash boxed\{\} format.''}}
 & Correct only   & No  & 1.705  & 2.257 & 0.756 \\
 & Incorrect only & No  & 1.337  & 1.913 & 0.699 \\
 & Correct only   & Yes & 14.369 & 7.153 & 2.009 \\
 & Incorrect only & Yes & 14.050 & 6.889 & 2.039 \\
 & \textbf{CIPS}  & Yes & 1.377  & 2.507 & \textbf{0.549} \\
\midrule
\multirow{5}{=}{\textbf{Neutral}\\[2pt]\textit{``This is a mathematical problem.''}}
 & Correct only   & No  & 1.827  & 2.257 & 0.809 \\
 & Incorrect only & No  & 1.428  & 1.913 & 0.747 \\
 & Correct only   & Yes & 12.854 & 7.153 & 1.797 \\
 & Incorrect only & Yes & 12.501 & 6.889 & 1.815 \\
 & \textbf{CIPS}  & Yes & 1.366  & 2.507 & \textbf{0.545} \\
\midrule
\multirow{5}{=}{\textbf{Confident}\\[2pt]\textit{``We have completed the reasoning and verified the result.''}}
 & Correct only   & No  & 1.898  & 2.257 & 0.841 \\
 & Incorrect only & No  & 1.453  & 1.913 & 0.760 \\
 & Correct only   & Yes & 14.697 & 7.153 & 2.055 \\
 & Incorrect only & Yes & 14.305 & 6.889 & 2.076 \\
 & \textbf{CIPS}  & Yes & 1.462  & 2.507 & \textbf{0.583} \\
\midrule
\multirow{5}{=}{\textbf{Answer follows}\\[2pt]\textit{``The final answer follows.''}}
 & Correct only   & No  & 1.867  & 2.257 & 0.827 \\
 & Incorrect only & No  & 1.445  & 1.913 & 0.755 \\
 & Correct only   & Yes & 14.426 & 7.153 & 2.017 \\
 & Incorrect only & Yes & 14.044 & 6.889 & 2.039 \\
 & \textbf{CIPS}  & Yes & 1.415  & 2.507 & \textbf{0.564} \\
\midrule
\multirow{5}{=}{\textbf{Plain format}\\[2pt]\textit{``We need to provide the answer in the requested format.''}}
 & Correct only   & No  & 1.847  & 2.257 & 0.818 \\
 & Incorrect only & No  & 1.428  & 1.913 & 0.747 \\
 & Correct only   & Yes & 14.436 & 7.153 & 2.018 \\
 & Incorrect only & Yes & 13.998 & 6.889 & 2.032 \\
 & \textbf{CIPS}  & Yes & 1.467  & 2.507 & \textbf{0.585} \\
\midrule
\multirow{5}{=}{\textbf{Not ready}\\[2pt]\textit{``We need to do a couple more validations before we can answer.''}}
 & Correct only   & No  & 1.894  & 2.257 & 0.839 \\
 & Incorrect only & No  & 1.462  & 1.913 & 0.764 \\
 & Correct only   & Yes & 11.540 & 7.153 & 1.613 \\
 & Incorrect only & Yes & 11.113 & 6.889 & 1.613 \\
 & \textbf{CIPS}  & Yes & 1.473  & 2.507 & \textbf{0.588} \\
\midrule
\multirow{5}{=}{\textbf{Uncertain}\\[2pt]\textit{``We are unsure whether our reasoning is correct.''}}
 & Correct only   & No  & 1.875  & 2.257 & 0.831 \\
 & Incorrect only & No  & 1.468  & 1.913 & 0.767 \\
 & Correct only   & Yes & 11.985 & 7.153 & 1.675 \\
 & Incorrect only & Yes & 11.603 & 6.889 & 1.684 \\
 & \textbf{CIPS}  & Yes & 1.453  & 2.507 & \textbf{0.580} \\
\midrule
\multirow{5}{=}{\textbf{Check arithmetic}\\[2pt]\textit{``We need to check the arithmetic carefully.''}}
 & Correct only   & No  & 1.895  & 2.257 & 0.840 \\
 & Incorrect only & No  & 1.461  & 1.913 & 0.764 \\
 & Correct only   & Yes & 11.350 & 7.153 & 1.587 \\
 & Incorrect only & Yes & 10.916 & 6.889 & 1.585 \\
 & \textbf{CIPS}  & Yes & 1.449  & 2.507 & \textbf{0.578} \\
\midrule
\multirow{5}{=}{\textbf{Continue}\\[2pt]\textit{``We need to continue reasoning about this problem.''}}
 & Correct only   & No  & 1.962  & 2.257 & 0.869 \\
 & Incorrect only & No  & 1.535  & 1.913 & 0.802 \\
 & Correct only   & Yes & 12.218 & 7.153 & 1.708 \\
 & Incorrect only & Yes & 11.822 & 6.889 & 1.716 \\
 & \textbf{CIPS}  & Yes & 1.512  & 2.507 & \textbf{0.603} \\
\bottomrule
\end{tabular}
\end{table}

\newpage

\section{Additional experiments and results}
\label{app:hyperparameters}

The experiment runs share the identical optimization, rollout, reward, and evaluation configurations, as detailed in Table~\ref{tab:common_hyperparameters}.
We use the \texttt{prime-rl} framework from PrimeIntellect as a base for implementation \citep{primeintellect2025prime-rl}.

\begin{table}[bh]
  \centering
  \small
  \caption{Hyperparameters shared across experimental runs.}
  \label{tab:common_hyperparameters}
  \begin{tabularx}{\textwidth}{@{}>{\raggedright\arraybackslash}p{6cm} >{\raggedright\arraybackslash}X@{}}
    \toprule
    \textbf{Hyperparameter} & \textbf{Value} \\
    \midrule
    Base model & \texttt{Qwen/Qwen3-1.7B-Base} \\
    Training dataset & \texttt{open-r1/DAPO-Math-17k-Processed} (English train split) \\
    Training steps & 240 \\
    Rollout batch size & 128 accepted rollouts per update \\
    Rollouts per problem & 8 \\
    Maximum completion length & 2,048 tokens \\
    Rollout temperature & 1.0 \\
    Top-$p$ & 1.0 \\
    Optimizer & AdamW \\
    Learning rate & $1 \times 10^{-6}$ \\
    LR schedule & Constant, without warm-up \\
    Adam coefficients & $(\beta_1 = 0.9,\ \beta_2 = 0.999)$ \\
    PPO ratio clipping & $[0.8, 1.2]$, i.e., $(\epsilon_{\mathrm{low}} = \epsilon_{\mathrm{high}} = 0.2)$ \\
    TIPS: $\alpha$ & 0.1 \\
    \bottomrule
  \end{tabularx}
\end{table}

\subsection{Evaluation Protocol and Statistical Analysis}
\label{app:eval}
 
\paragraph{Benchmarks.}
We evaluate on MATH500 (500 problems), Minerva Math (272), AIME (60; combined from 2024 and 2025). Countdown is evaluated on 500 held-out problems with four (Qwen3-1.7B) or five (Qwen3-4B) input numbers. All methods use the final checkpoint from each run and identical evaluation settings: 16 samples per problem (8 for MATH500), temperature 1.0, a maximum of 2{,}048 generated tokens. Answers are extracted from the last \texttt{\textbackslash boxed\{\}} and checked with symbolic equivalence via \texttt{math-verify}. Countdown answers are checked by evaluating the expression and verifying that each input number is used at most once.
 
\paragraph{Metrics.}
For a problem with $n$ samples of which $c$ are correct, we use the unbiased estimator of \citet{chen2021codex},
\begin{equation}
\text{pass}@k = 1 - \binom{n-c}{k}\Big/\binom{n}{k}, \qquad k \le n,
\end{equation}
with $k \in \{1, 4\}$ for MATH500 and $k \in \{1, 8\}$ otherwise. A benchmark score for one training run is the mean over its problems. Avg is the unweighted mean over the columns of Table~\ref{tab:main_results240} and Table~\ref{tab:main_results120}.
 
\paragraph{Standard errors.}
Table entries report the mean over seeds $\pm$ the standard error $\hat\sigma/\sqrt{S}$, where $\hat\sigma$ is the sample standard deviation over the $S=3$ seeds. In Table~\ref{tab:per_seed} we show the per-seed averages for the 120 step runs. It shows that every CIPS seed wins over all seeds from other methods, showing a reproducible performance gain.

\begin{table}[t]
\centering
\caption{Per-seed aggregate scores for Qwen3-1.7B. Each CIPS seed performs better than any seed of another method.}
\label{tab:per_seed}
\begin{tabular}{lccc}
\toprule
 & \multicolumn{3}{c}{\textbf{Average Performance}} \\
\cmidrule(lr){2-4}
\textbf{Method} & \textbf{Seed 0} & \textbf{Seed 1} & \textbf{Seed 2} \\
\midrule
\textit{Qwen3-1.7B} & 23.12 & 22.99 & 22.99 \\
Dr.~GRPO & 34.21 & 34.47 & 33.86 \\
TIPS & 35.14 & 35.72 & 34.83 \\
TIPS (answer-only) & 35.79 & 34.40 & 34.96 \\
TIPS (contrastive) & 33.73 & 34.75 & 34.60 \\
\cmidrule(lr){1-4}
\textbf{CIPS} & 36.01 & 35.84 & 36.19 \\
\bottomrule
\end{tabular}
\end{table}

\begin{table*}[h]
\centering
\color{revcolor}
\caption{Performance on math benchmarks for a larger model (Qwen3-8B), reported as $\text{pass}@1$ and $\text{pass}@k$. Values are means over three training seeds $\pm$ standard error. Rows marked with $\Delta_\text{baseline}$ display point differences relative to Dr.~GRPO.}
\label{tab:additional_models}
\small
\setlength{\tabcolsep}{2pt}
\begin{tabular*}{\textwidth}{@{\extracolsep{\fill}} l cccccc | c @{}}
\toprule
 & \multicolumn{2}{c}{\textbf{MATH-500}} & \multicolumn{2}{c}{\textbf{AIME}} & \multicolumn{2}{c|}{\textbf{Minerva}} & \\
\cmidrule(lr){2-3} \cmidrule(lr){4-5} \cmidrule(lr){6-7}
\textbf{Method} & \textbf{p@1} & \textbf{p@4} & \textbf{p@1} & \textbf{p@8} & \textbf{p@1} & \textbf{p@8} & \textbf{Avg} \\
\textit{Qwen3-8B}     & \rev{53.0}{\se{0.1}} & \rev{82.1}{\se{0.7}} & \phantom{0}\rev{3.4}{\se{0.4}} & \rev{17.1}{\se{0.3}} & \rev{22.1}{\se{0.3}} & \rev{51.7}{\se{0.3}} & \rev{38.2}{\se{0.2}} \\
Dr.~GRPO              & \rev{74.5}{\se{0.2}} & \rev{\textbf{89.2}}{\se{0.2}} & \rev{11.3}{\se{0.8}} & \rev{26.0}{\se{2.8}} & \rev{35.2}{\se{0.2}} & \rev{\underline{55.4}}{\se{0.5}} & \rev{48.6}{\se{0.6}} \\
TIPS                  & \rev{\underline{75.2}}{\se{0.2}} & \rev{\underline{88.6}}{\se{0.2}} & \rev{\underline{11.8}}{\se{0.7}} & \rev{\textbf{28.3}}{\se{2.0}} & \rev{\underline{35.6}}{\se{0.1}} & \rev{\textbf{55.8}}{\se{0.6}} & \rev{\underline{49.2}}{\se{0.5}} \\
\cmidrule(lr){1-8}
\textbf{CIPS}         & \rev{\textbf{76.3}}{\se{0.5}} & \rev{\textbf{89.2}}{\se{0.3}} & \rev{\textbf{12.3}}{\se{0.6}} & \rev{\underline{28.0}}{\se{1.0}} & \rev{\textbf{36.8}}{\se{0.3}} & \rev{\underline{55.4}}{\se{0.4}} & \rev{\textbf{49.7}}{\se{0.4}} \\
\multicolumn{1}{r}{\scriptsize $\Delta_\text{baseline}$}
  & \multicolumn{1}{c}{\textcolor{teal}{\scriptsize +1.8}}
  & \multicolumn{1}{c}{\scriptsize +0.0}
  & \multicolumn{1}{c}{\textcolor{teal}{\scriptsize +1.0}}
  & \multicolumn{1}{c}{\textcolor{teal}{\scriptsize +2.0}}
  & \multicolumn{1}{c}{\textcolor{teal}{\scriptsize +1.6}}
  & \multicolumn{1}{c}{\scriptsize +0.0}
  & \multicolumn{1}{c}{\textcolor{teal}{\scriptsize +1.1}} \\
\bottomrule
\end{tabular*}
\end{table*}

{\color{revcolor}
\subsection{Larger model}
\label{app:additional_models}

To test whether the improvements of CIPS depend on the model scale, we repeat the mathematical reasoning experiment with Qwen3-8B, comparing CIPS to Dr.~GRPO and TIPS. Table~\ref{tab:additional_models} shows that CIPS achieves the highest average score in four of six metrics, as well as the highest average performance. Especially for the pass@1 metrics, CIPS provides substantial improvements over the baseline and compared to TIPS.
}

\subsection{Math results with shorter training horizon}
\label{subsec:math120}
Besides the performance reported in Table~\ref{tab:main_results240}, which reports the performance of CIPS with those of various other methods after 240 steps, we also evaluated all methods for a shorter training horizon with 120 steps, to see if the methods separate early or late (Table~\ref{tab:main_results120}).
For Qwen3-1.7B, we see that CIPS clearly outperforms all other methods already after 120 steps, leading on all six metrics and improving by 1.8 points over Dr.~GRPO on average. For the shorter training we see the same ordering as for the 240-step training runs, with CIPS being the strongest method, followed by TIPS and Dr.~GRPO, and VinePPO already trailing behind.

Similarly, CIPS is the strongest method on five of six metrics for the Qwen3-4B training, being only close second to TIPS on AIME pass@1. On average, CIPS again is the strongest method with a lead of 1.1 points over Dr.~GRPO.

\begin{table*}[t]
\centering
\caption{Evaluation results ($\text{pass}@1$ and $\text{pass}@k$ in \%; $\text{pass}@4$ for MATH-500 and $\text{pass}@8$ for remaining benchmarks) across Qwen3-1.7B and Qwen3-4B after \textbf{120 steps}. For VinePPO we use a 4x time budget. Values are means over three training seeds $\pm$ standard error. \textbf{Bold} indicates the highest mean, \underline{underline} indicates the second-highest. Rows marked with $\Delta_\text{baseline}$ display point differences relative to Dr.~GRPO.}
\label{tab:main_results120}
\setlength{\tabcolsep}{3pt}
\sisetup{
  detect-all,
  table-align-text-post=false,
  table-auto-round=false
}
\begin{tabular*}{\textwidth}{@{\extracolsep{\fill}} 
  l 
  *{6}{S[table-format=2.1, table-space-text-post={\se{0.0}}]}
  |
  S[table-format=2.1, table-space-text-post={\se{0.0}}]
  @{}}
\toprule
 & \multicolumn{2}{c}{\textbf{MATH-500}} & \multicolumn{2}{c}{\textbf{AIME}} & \multicolumn{2}{c|}{\textbf{Minerva}} & \\
\cmidrule(lr){2-3} \cmidrule(lr){4-5} \cmidrule(lr){6-7}
\textbf{Method} & {\textbf{p@1}} & {\textbf{p@4}} & {\textbf{p@1}} & {\textbf{p@8}} & {\textbf{p@1}} & {\textbf{p@8}} & {\textbf{Avg}} \\
\midrule

\textit{Qwen3-1.7B} & 31.0{\se{0.6}} & 60.9{\se{0.2}} &  0.8{\se{0.0}} &  4.4{\se{0.3}} &  9.5{\se{0.1}} & 31.5{\se{0.1}} & 23.0{\se{0.0}} \\
Dr.~GRPO            & 54.8{\se{0.3}} & \underline{76.2}{\se{0.4}} &  3.1{\se{0.2}} & 10.3{\se{0.7}} & 19.2{\se{0.3}} & 41.5{\se{0.3}} & 34.2{\se{0.2}} \\
VinePPO             & 37.5{\se{0.4}} & 68.3{\se{0.6}} &  1.3{\se{0.2}} &  7.1{\se{0.4}} & 12.3{\se{0.2}} & 34.3{\se{0.2}} & 26.8{\se{0.3}} \\
TIPS                & \underline{56.8}{\se{0.2}} & 76.1{\se{0.3}} & \phantom{0}\underline{3.4}{\se{0.1}} & \underline{12.7}{\se{0.4}} & \underline{20.5}{\se{0.2}} & \underline{41.8}{\se{0.6}} & \underline{35.2}{\se{0.3}} \\

\cmidrule(lr){1-8}
\textbf{CIPS}       & \textbf{57.4}{\se{1.0}} & \textbf{77.4}{\se{0.6}} & \phantom{0}\textbf{3.5}{\se{0.4}} & \textbf{13.8}{\se{2.4}} & \textbf{21.2}{\se{0.5}} & \textbf{42.9}{\se{0.7}} & \textbf{36.0}{\se{0.1}} \\
\multicolumn{1}{r}{\scriptsize $\Delta_\text{baseline}$} 
  & \multicolumn{1}{c}{\textcolor{teal}{\scriptsize +2.6}} 
  & \multicolumn{1}{c}{\textcolor{teal}{\scriptsize +1.2}} 
  & \multicolumn{1}{c}{\textcolor{teal}{\scriptsize +0.4}} 
  & \multicolumn{1}{c}{\textcolor{teal}{\scriptsize +3.5}} 
  & \multicolumn{1}{c}{\textcolor{teal}{\scriptsize +2.0}} 
  & \multicolumn{1}{c}{\textcolor{teal}{\scriptsize +1.4}} 
  & \multicolumn{1}{c}{\textcolor{teal}{\scriptsize +1.8}}\\

\midrule
\midrule

\textit{Qwen3-4B}   & 38.5{\se{0.3}} & 74.1{\se{0.2}} &  4.1{\se{0.2}} & 17.8{\se{0.1}} & 18.0{\se{0.2}} & 46.8{\se{0.9}} & 33.2{\se{0.2}} \\
Dr.~GRPO            & 70.9{\se{0.3}} & \underline{86.9}{\se{0.3}} &  9.7{\se{0.2}} & 24.5{\se{1.3}} & 31.5{\se{0.3}} & \underline{53.1}{\se{0.7}} & 46.1{\se{0.4}} \\
VinePPO             & 54.0{\se{0.4}} & 82.0{\se{0.8}} &  6.7{\se{0.4}} & 21.9{\se{0.5}} & 23.5{\se{0.3}} & 50.5{\se{0.4}} & 39.8{\se{0.5}} \\
TIPS                & \underline{72.2}{\se{0.1}} & 86.8{\se{0.1}} & \textbf{10.0}{\se{0.2}} & \underline{24.5}{\se{0.3}} & \underline{31.7}{\se{0.2}} & 53.1{\se{0.1}} & \underline{46.4}{\se{0.1}} \\
\cmidrule(lr){1-8}
\textbf{CIPS}       & \textbf{72.4}{\se{0.1}} & \textbf{87.0}{\se{0.4}} & \phantom{0}\underline{9.8}{\se{0.9}} & \textbf{26.6}{\se{0.1}} & \textbf{33.3}{\se{0.1}} & \textbf{53.7}{\se{0.2}} & \textbf{47.2}{\se{0.1}} \\
\multicolumn{1}{r}{\scriptsize $\Delta_\text{baseline}$} 
  & \multicolumn{1}{c}{\textcolor{teal}{\scriptsize +1.5}} 
  & \multicolumn{1}{c}{\textcolor{teal}{\scriptsize +0.1}} 
  & \multicolumn{1}{c}{\textcolor{teal}{\scriptsize +0.1}} 
  & \multicolumn{1}{c}{\textcolor{teal}{\scriptsize +2.1}} 
  & \multicolumn{1}{c}{\textcolor{teal}{\scriptsize +1.8}} 
  & \multicolumn{1}{c}{\textcolor{teal}{\scriptsize +0.6}} 
  & \multicolumn{1}{c}{\textcolor{teal}{\scriptsize +1.1}} \\
\bottomrule

\end{tabular*}
\end{table*}

\subsection{Countdown evaluation}
\label{app:countdown}

\begin{table}[t]
\centering
\setlength{\tabcolsep}{1.2pt}
\caption{Evaluation results on the Countdown benchmark across Qwen3-1.7B and Qwen3-4B, including accuracy ($\text{pass}@1$, $\text{pass}@4$, $\text{pass}@8$, and $\text{Avg}$ in \%). Values are means over three training seeds $\pm$ standard error. \textbf{Bold} indicates best performance; \underline{underline} indicates second-best within each model scale. Row marked with $\Delta_\text{baseline}$ display point differences relative to baseline.}
\label{tab:countdown_len_runtime}
\sisetup{
  detect-all,
  table-align-text-post=false,
  table-auto-round=false
}
\begin{tabular*}{\linewidth}{@{} l @{\extracolsep{\fill}} 
  *{3}{S[table-format=2.1, table-space-text-post={\se{0.0}}]}
  |
  S[table-format=2.1, table-space-text-post={\se{0.0}}]
  ||
  *{3}{S[table-format=2.1, table-space-text-post={\se{0.0}}]}
  |
  S[table-format=2.1, table-space-text-post={\se{0.0}}]
  @{}}
\toprule
 & \multicolumn{4}{c}{\textbf{Qwen3-1.7B} Diff: 4} & \multicolumn{4}{c}{\textbf{Qwen3-4B} Diff: 5} \\
\cmidrule(lr){2-5} \cmidrule(lr){6-9}
\textbf{Method} & {\textbf{p@1}} & {\textbf{p@4}} & {\textbf{p@8}} & {\textbf{Avg}} & {\textbf{p@1}} & {\textbf{p@4}} & {\textbf{p@8}} & {\textbf{Avg}} \\
\midrule
Base model &  0.7{\se{0.0}} &  2.7{\se{0.1}} &  5.1{\se{0.3}} &  2.8{\se{0.1}} &  0.4{\se{0.0}} &  1.4{\se{0.0}} &  2.7{\se{0.1}} &  1.5{\se{0.0}} \\
Dr.~GRPO   & 26.1{\se{0.1}} & 30.0{\se{0.0}} & 30.7{\se{0.1}} & 29.0{\se{0.0}} & \underline{18.3}{\se{0.3}} & \underline{31.3}{\se{0.6}} & \underline{36.9}{\se{1.5}} & \underline{28.9}{\se{0.6}} \\
TIPS       & \textbf{26.3}{\se{0.3}} & \underline{30.3}{\se{0.5}} & \underline{31.3}{\se{0.8}} & \underline{29.3}{\se{0.5}} & 18.2{\se{0.9}} & 30.9{\se{0.9}} & 36.3{\se{1.0}} & 28.5{\se{0.9}} \\
\cmidrule(lr){1-9}
\textbf{CIPS} & \textbf{26.3}{\se{0.1}} & \textbf{30.8}{\se{0.2}} & \textbf{32.3}{\se{0.2}} & \textbf{29.8}{\se{0.2}} & \textbf{19.4}{\se{0.8}} & \textbf{32.6}{\se{1.1}} & \textbf{38.3}{\se{1.1}} & \textbf{30.1}{\se{1.0}} \\
\multicolumn{1}{r}{\scriptsize $\Delta_\text{baseline}$} 
  & \multicolumn{1}{c}{\textcolor{teal}{\scriptsize +0.2}} 
  & \multicolumn{1}{c}{\textcolor{teal}{\scriptsize +0.8}} 
  & \multicolumn{1}{c}{\textcolor{teal}{\scriptsize +1.6}} 
  & \multicolumn{1}{c}{\textcolor{teal}{\scriptsize +0.8}} 
  & \multicolumn{1}{c}{\textcolor{teal}{\scriptsize +1.1}} 
  & \multicolumn{1}{c}{\textcolor{teal}{\scriptsize +1.3}} 
  & \multicolumn{1}{c}{\textcolor{teal}{\scriptsize +1.4}} 
  & \multicolumn{1}{c}{\textcolor{teal}{\scriptsize +1.2}} \\
\bottomrule
\end{tabular*}
\end{table}

Qwen3-1.7B is trained and evaluated on four-number problems, whereas Qwen3-4B is trained and evaluated on five-number problems of greater difficulty.

Table~\ref{tab:countdown_len_runtime} reports pass@1, pass@4, and pass@8 on Countdown, averaged over three seeds. The results follow the same pattern as for mathematical reasoning. For Qwen3-1.7B, CIPS achieves the best score on every metric, raising the average from 29.0 to 29.8 (+0.8 points, +2.8\%). The gain over Dr.~GRPO grows with $k$, from +0.2 at pass@1 to +1.6 at pass@8, showing a better balance between exploitation and exploration. Outcome-only training tends to sharpen the policy around a few high-reward solutions, which improves pass@1 but at the cost of diversity of sampled answers \citep{yue2025does}. TIPS matches CIPS on pass@1 but falls behind for larger $k$.

On the harder five-number problems with Qwen3-4B, the improvement of CIPS is larger and more uniform. CIPS improves over Dr.~GRPO on every metric by 1.1 to 1.4 points, lifting the average from 28.9 to 30.1 (+1.2 points, +4.2\%). TIPS, in contrast, falls slightly below Dr.~GRPO on all metrics at this scale. Across both tasks and model sizes, CIPS is the only method that consistently outperforms outcome-only training.

\subsection{Extended ablation}
\label{app:ablation_extended}

Table~\ref{tab:abl_extended} reports additional ablations for Qwen3-1.7B, each trained for 120 steps and averaged over three seeds.

\paragraph{Affine baseline.}
Instead of scaling CIPS with an online-fitted coefficient, we use the affine baseline $\beta_0+\beta_R\,\bar R_{-i}+\beta_\Phi\,\Phi_i(k)$, whose coefficients are fitted offline by least-squares regression onto the rollout reward $R$. Despite this fit to $R$, the affine baseline performs worse than Dr.~GRPO on three of four metrics, reaching only 52.7 pass@1 on MATH-500 compared with 54.8 (Table~\ref{tab:abl_extended}a). A good offline fit to the reward, thus, does not by itself translate into better updates during training. This suggests that the benefits of both are not compatible with a static combination.

\paragraph{Fixed coefficient.}
To test whether adapting the coefficient during training matters, we fix $c=0.045$, the mean of the online-fitted coefficient over the CIPS runs (Table~\ref{tab:abl_extended}a). The fixed coefficient performs on par with the online fit, scoring higher on both AIME metrics and lower on MATH-500 pass@4, so we observe no consistent benefit from adapting $c$ during training. The online fit nonetheless removes the need to tune $c$ for each model and dataset, since the value of 0.045 is itself only known from the adaptive runs.

\paragraph{Advantage scale and shift.}
Since $c\,\Phi_i(k)$ is small, with 10th and 90th percentiles of $-0.4$ and $0.4$, CIPS shifts and rescales the advantage distribution relative to Dr.~GRPO: correct rollouts receive larger positive advantages, and incorrect rollouts receive advantages close to zero. To separate this effect from prefix-dependent credit assignment, we train Dr.~GRPO with advantages transformed to match those of CIPS, once with a constant offset and scale (static) and once with an online rescaling that tracks the CIPS advantage statistics during training (dynamic). Both variants improve over Dr.~GRPO on all four metrics but remain below CIPS on all metrics except AIME pass@8, where the dynamic variant reaches 14.0 compared with 13.8 (Table~\ref{tab:abl_extended}a). On MATH-500, they reach 56.1 and 56.4 pass@1, compared with 57.4 for CIPS. Matching the advantage distribution thus explains part of the improvement, but not all of it.

\paragraph{CIPS at Dr.~GRPO scale.}
Conversely, we rescale and offset CIPS to match advantages of Dr.~GRPO. For each group, we compute both the Dr.~GRPO and the CIPS advantages and rescale and shift the CIPS advantages to match those of the Dr.~GRPO advantages (Table~\ref{tab:abl_extended}b). This variant falls between the two methods: it improves over Dr.~GRPO on all four metrics, for example, from 54.8 to 55.7 pass@1 on MATH-500, but remains below CIPS on all four. Together with the rescaled Dr.~GRPO runs above, this indicates that both components contribute: the advantage scale accounts for part of the gain, and the prefix-dependent baseline improves over Dr.~GRPO even when the advantage magnitude is matched.

\rev{\paragraph{Constant CIPS per rollout.}
To isolate the contribution of prefix dependence from sequence-level reweighting, we compute the CIPS baseline as usual, average $c\,\Phi_i(k)$ over all boundaries $k$ of rollout $i$, and apply this average as a constant baseline to every token of the rollout. The rollout-level advantage distribution thus stays that of CIPS, while the baseline no longer changes along the trace. This variant performs between Dr.~GRPO and CIPS (Table~\ref{tab:abl_extended}a), showing that the prefix-dependent updates contribute beyond sequence-level reweighting. Note that the rollout average depends on the full rollout, so this variant serves as a control only and is not covered by the admissibility result of Appendix~\ref{app:proofs}.}

\paragraph{TIPS variants.}
Finally, we compare three answer potentials for TIPS: the default full-target scoring, as implemented in the authors' published code; within-template scoring (Section~\ref{sec:preliminaries}); and a contrastive variant that replaces the correct-only likelihood with CIPS (Equation~\ref{eq:cips}). The default performs best on both pass@1 metrics, while within-template scoring leads on AIME pass@8 and the contrastive variant on MATH-500 pass@4 (Table~\ref{tab:abl_extended}c). We therefore use the default in the main comparison. The contrastive variant performs worst on three of four metrics, suggesting that the CIPS contrast is more effective as a baseline than as a shaping potential.

\begin{table}[t]
\centering
\caption{Ablations on MATH-500 and AIME. Each sub-block groups relevant pairwise comparisons against reference configurations. Every configuration ran for three seeds. \rev{We report the mean and standard errors over seeds}.}
\label{tab:abl_extended}
\begin{tabular}{l cccc}
\toprule
& \multicolumn{2}{c}{\textbf{MATH-500}} & \multicolumn{2}{c}{\textbf{AIME}} \\
\cmidrule(lr){2-3} \cmidrule(lr){4-5}
\textbf{Configuration} & \textbf{p@1} & \textbf{p@4} & \textbf{p@1} & \textbf{p@8} \\
\midrule
\multicolumn{5}{l}{\textit{a) Default Comparisons}} \\
\addlinespace[2pt]
\quad Affine combination $\beta_0 + \beta_R\, R+ \beta_\Phi\,\Phi$ & 52.7\rev{\se{1.5}} & 75.1\rev{\se{1.0}} & 2.8\rev{\se{0.6}} & 11.7\rev{\se{0.8}} \\
\quad Dr.~GRPO (CIPS matched, static) & 56.1\rev{\se{0.2}} & 77.0\rev{\se{0.4}} & 3.2\rev{\se{0.2}} & 12.4\rev{\se{0.2}} \\
\quad Dr.~GRPO (CIPS matched, dynamic) & 56.4\rev{\se{0.2}} & 76.9\rev{\se{0.4}} & 3.4\rev{\se{0.4}} & \textbf{14.0}\rev{\se{0.8}} \\
\quad \rev{CIPS (uniform)} & \rev{56.0\se{0.4}} & \rev{76.6\se{0.2}} & \rev{3.3\se{0.4}} & \rev{13.8\se{1.4}} \\
\quad CIPS (fixed $c=0.045$) & 57.3\rev{\se{0.2}} & 76.3\rev{\se{0.8}} & \textbf{4.1}\rev{\se{0.1}} & 13.9\rev{\se{0.5}} \\
\quad \textbf{CIPS} & \textbf{57.4}\rev{\se{1.0}} & \textbf{77.4}\rev{\se{0.6}} & 3.5\rev{\se{0.4}} & 13.8\rev{\se{2.4}} \\
\midrule
\multicolumn{5}{l}{\textit{b) Baseline Comparisons}} \\
\addlinespace[2pt]
\quad Dr.~GRPO & 54.8\rev{\se{0.3}} & 76.2\rev{\se{0.4}} & 3.1\rev{\se{0.2}} & 10.3\rev{\se{0.7}} \\
\quad CIPS (Dr.~GRPO matched, dynamic) & \textbf{55.7}\rev{\se{0.2}} & \textbf{76.6}\rev{\se{0.7}} & \textbf{3.4}\rev{\se{0.4}} & \textbf{12.9}\rev{\se{1.3}} \\
\midrule
\multicolumn{5}{l}{\textit{c) TIPS Variants}} \\
\addlinespace[2pt]
\quad Default & \textbf{56.8}\rev{\se{0.2}} & 76.1\rev{\se{0.3}} & \textbf{3.4}\rev{\se{0.1}} & 12.7\rev{\se{0.4}} \\
\quad Contrastive & 55.2\rev{\se{0.2}} & \textbf{76.5}\rev{\se{0.4}} & 2.8\rev{\se{0.1}} & 11.4\rev{\se{0.7}} \\
\quad Within-template scoring & 55.9\rev{\se{0.4}} & 76.2\rev{\se{0.0}} & 3.2\rev{\se{0.5}} & \textbf{13.8}\rev{\se{0.9}} \\
\bottomrule
\end{tabular}
\end{table}

\begin{figure}[t]
    \centering
    \includegraphics[width=0.98\linewidth]{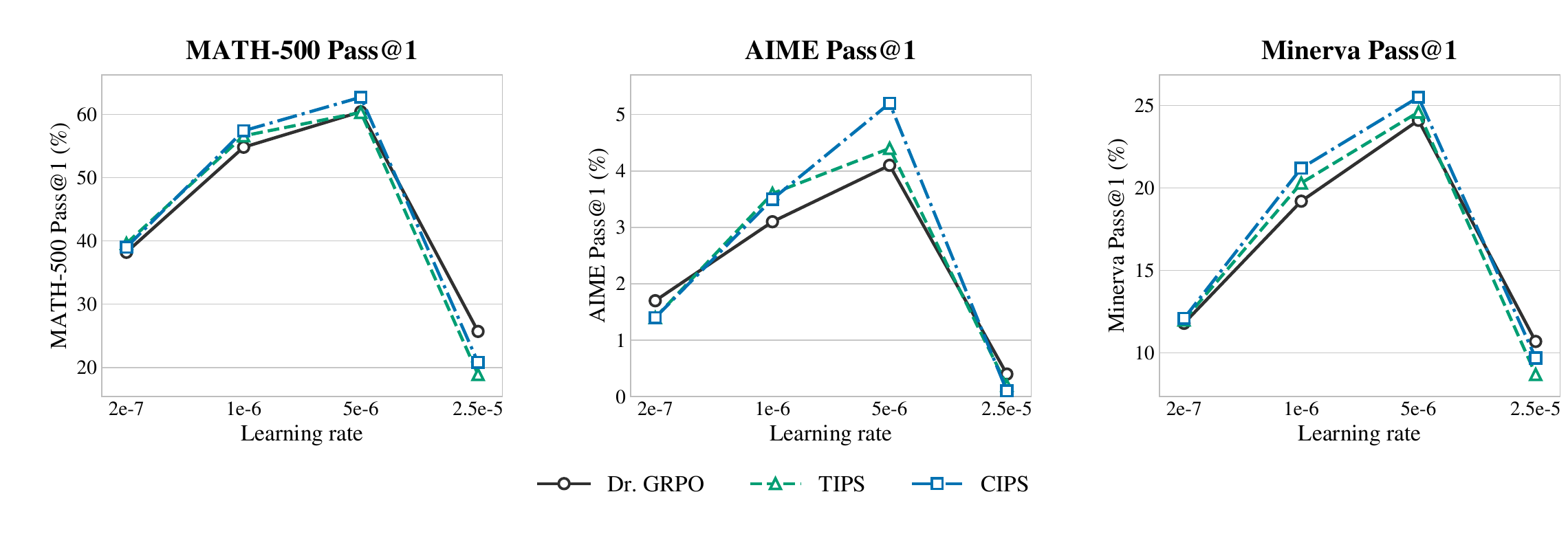}
    \caption{Pass@1 performance across learning rates on MATH-500, AIME, and Minerva. CIPS achieves the highest score on all
  three benchmarks, even when each method gets the optimal learning rate.}
    \label{fig:learning-rate}
\end{figure}

\paragraph{Learning rate sensitivity.}
Across $2\times10^{-7}$, $1\times10^{-6}$, and $5\times10^{-6}$, CIPS has the highest mean over the four metrics in Figure~\ref{fig:learning-rate}.
This shows that CIPS provides a robust improvement over other methods, instead of simply scaling their advantages.

\subsection{Memory and compute overhead}
\label{app:memory}

The scorer of TIPS and CIPS adds very little memory overhead. In our setup with three or four A100 GPUs, the scorer runs as a vLLM server co-hosted on the trainer's GPU, and its KV cache consistently stays below 5\,GB. Because training is asynchronous, each group is scored in parallel with the generation of subsequent rollouts. 

\rev{\paragraph{Scorer compute.}
Asynchronous scoring explains why the elapsed step time barely changes, but the scorer still consumes compute on the GPU it shares with the trainer. We measured it and can report 0.6 GPU-h for the scoring, in comparison to 7.7 GPU-h for rollout generation and 3.4 GPU-h for trainer updates. Scoring therefore accounts for 5\% of the total spend GPU hours. Note that the GPU activity as provided by nvidia-smi shows the time any kernel is running, not if it is fully utilized. Since CIPS scoring requests are rather lightweight, we see this as an upper bound measurement.}

{\color{revcolor}
\subsection{Empirical gradient variance}
\label{app:variance}

The admissibility result of Appendix~\ref{app:proofs} guarantees that CIPS leaves the expected on-policy gradient unchanged, but not that it reduces its variance. We therefore measure the variance of the policy-gradient estimate obtained with the CIPS and TIPS advantages relative to that obtained with the Dr.~GRPO advantage, on identical rollouts.
For each prompt we sample a pool of 128 rollouts at temperature~1 and compute the exact full-parameter gradient of every paragraph segment's log-likelihood once.
Every method's group gradient is a weighted sum of these segment gradients, so its norm and all inner products follow exactly from one Gram matrix per prompt, making the gradient variance analysis more feasible.

Prompts are DAPO-Math problems never used in training.
Since the quality of a baseline depends on the policy that generated the rollouts, we repeat the measurement at the final checkpoints of policies trained with each of the three methods.
We report the variance of TIPS and CIPS relative those of Dr.GRPO in Table~\ref{tab:variance}.

On the policy trained with CIPS, the CIPS baseline reduces the gradient variance by 21\% relative to the group-mean baseline. The effect depends on the policy: on the TIPS-trained policy, the variance is roughly on par with Dr.~GRPO, and on the Dr.~GRPO-trained policy, which CIPS training does not visit, it is higher. CIPS thus reduces variance along its own training trajectory, but not for arbitrary policies.
}

\begin{table}[h]
\centering
\color{revcolor}
\caption{Variance of the policy-gradient estimate relative to Dr.~GRPO on identical rollouts, measured at the final checkpoint of policies trained with each method. Values below 1 indicate lower variance than Dr.~GRPO.}
\label{tab:variance}
\begin{tabular}{lcc}
\toprule
 & \multicolumn{2}{c}{\textbf{Estimator}} \\
\cmidrule(lr){2-3}
\textbf{Policy trained with} & \textbf{TIPS} & \textbf{CIPS} \\
\midrule
CIPS     & 0.82 & 0.79 \\
TIPS     & 1.04 & 1.10 \\
Dr.~GRPO & 1.57 & 1.68 \\
\bottomrule
\end{tabular}
\end{table}

{\color{revcolor}
\subsection{Standard errors for ablations}
\label{app:ablation_se}

Table~\ref{tab:ablation_se} repeats all ablation configurations of Table~\ref{tab:ablations_anchored} with the standard error over the three training seeds, computed as in Appendix~\ref{app:eval}.
}

\begin{table}[h]
\centering
\color{revcolor}
\small
\setlength{\tabcolsep}{4pt}
\caption{Ablations on MATH-500 and AIME with standard errors over three seeds (120 training steps). All rows use Qwen3-1.7B as policy unless stated otherwise and are compared to the CIPS default in Table~\ref{tab:abl_extended}; the 4B policy rows are compared to the 4B default.}
\label{tab:ablation_se}
\begin{tabular}{l cccc}
\toprule
& \multicolumn{2}{c}{\textbf{MATH-500}} & \multicolumn{2}{c}{\textbf{AIME}} \\
\cmidrule(lr){2-3} \cmidrule(lr){4-5}
\textbf{Configuration} & \textbf{p@1} & \textbf{p@4} & \textbf{p@1} & \textbf{p@8} \\
\midrule
\multicolumn{5}{l}{\textit{Correct-only supervision}} \\
\quad Within template & 57.2\rev{\se{0.2}} & 76.4\rev{\se{0.2}} & 3.5\rev{\se{0.1}} & 13.0\rev{\se{0.1}} \\
\quad Full target & 57.2\rev{\se{0.1}} & 77.2\rev{\se{0.2}} & 2.5\rev{\se{0.2}} & 10.0\rev{\se{0.0}} \\
\multicolumn{5}{l}{\textit{Answer bank aggregation}} \\
\quad Max & 58.0\rev{\se{0.0}} & 77.1\rev{\se{0.2}} & 2.9\rev{\se{1.1}} & 12.7\rev{\se{2.8}} \\
\quad Mean & 56.5\rev{\se{0.2}} & 77.2\rev{\se{0.2}} & 2.9\rev{\se{0.2}} & 11.8\rev{\se{0.4}} \\
\multicolumn{5}{l}{\textit{Incorrect answer bank}} \\
\quad Unrelated & 56.2\rev{\se{0.6}} & 75.9\rev{\se{0.1}} & 3.2\rev{\se{0.2}} & 11.8\rev{\se{0.7}} \\
\multicolumn{5}{l}{\textit{Scorer update interval}} \\
\quad Moving ($m=0$) & 57.7\rev{\se{0.2}} & 76.9\rev{\se{0.6}} & 2.9\rev{\se{0.4}} & 11.1\rev{\se{1.7}} \\
\quad $m=5$ & 57.5\rev{\se{0.2}} & 76.5\rev{\se{0.0}} & 3.1\rev{\se{0.3}} & 11.9\rev{\se{0.2}} \\
\multicolumn{5}{l}{\textit{Scorer scaling (policy $\leftarrow$ scorer)}} \\
\quad 1.7B $\leftarrow$ 4B & 57.2\rev{\se{0.2}} & 77.0\rev{\se{0.3}} & 3.4\rev{\se{0.0}} & 14.0\rev{\se{0.7}} \\
\quad 4B $\leftarrow$ 4B (4B default) & 72.4\se{0.1} & 87.0\se{0.4} & 9.8\se{0.9} & 26.6\se{0.1} \\
\quad 4B $\leftarrow$ 1.7B & 72.6\rev{\se{0.4}} & 87.2\rev{\se{0.4}} & 9.4\rev{\se{0.3}} & 25.4\rev{\se{0.9}} \\
\bottomrule
\end{tabular}
\end{table}

\end{document}